\pdfoutput=1
\documentclass{article}
\usepackage[final,sglblindworkshop]{neurips_2026}
\workshoptitle{Agentic AI for Biological Discovery: Toward Closed-Loop Life-Science Intelligence}
\usepackage[utf8]{inputenc}
\usepackage[T1]{fontenc}
\usepackage{hyperref}
\hypersetup{pdftitle={Approval Is Not Discovery: When Can a Model of the Scientist Steer a Discovery Agent?},pdfauthor={Nicholas Chen}}
\usepackage{url}
\usepackage{booktabs}
\usepackage{amsfonts}
\usepackage{amsmath}
\usepackage{amssymb}
\usepackage{amsthm}
\usepackage{nicefrac}
\usepackage{microtype}
\usepackage{graphicx}
\usepackage{xcolor}
\usepackage{enumitem}

\newtheorem{theorem}{Theorem}
\newtheorem{proposition}{Proposition}
\newtheorem{lemma}{Lemma}
\newtheorem{corollary}{Corollary}
\newcommand{\tF}{\mathsf{F}}
\newcommand{\tW}{\mathsf{W}}
\newcommand{\tS}{\mathsf{S}}
\newcommand{\tN}{\mathsf{N}}
\newcommand{\E}{\mathbb{E}}
\newcommand{\Prob}{\mathbb{P}}
\newcommand{\SC}{\mathrm{SC}}
\newcommand{\Agr}{\mathrm{Agr}}
\newcommand{\BV}{\mathrm{BV}}
\newcommand{\ind}{\mathbf{1}}

\title{Approval Is Not Discovery: When Can a Model of the Scientist Steer a Discovery Agent?\thanks{Extended version of a spotlight paper at the NeurIPS 2026 Workshop on Agentic AI for Biological Discovery (AgenticLS). Section~\ref{sec:related}, Corollary~\ref{cor:alt}, the last two experiments of Section~\ref{sec:exp}, and Appendix~\ref{app:ext} are new in this version.}}

\author{Nicholas Chen \\ University of California, Berkeley \\ \texttt{nchen06@berkeley.edu}}

\begin{document}

\maketitle

\begin{abstract}
AI agents increasingly propose scientific experiments, and scientists often decide which ones to pursue before outcomes are available. One criterion for delegating this review to a model is whether it agrees with a scientist as often as two independent reviews by that scientist agree with each other. We show that this criterion can certify a worse decision rule while rejecting a perfectly accurate one. We study a reviewer who sometimes correctly identifies whether an experiment would produce a hit in the assay and otherwise judges by plausibility. When careful review occurs less than half the time and plausibility sometimes disagrees with the outcome, the optimal predictor of approvals passes despite having lower balanced accuracy than a single review, while a model that predicts every outcome correctly fails. If reviews are independent and careful review is error-free with a constant rate below one half, four reviews per proposal identify the population hit rate without assays, whereas three do not. Recording the initial plausibility judgment reduces this requirement to two. In retrospective simulations on four genome-wide CRISPR screens, agents trained on approvals reach higher overall hit rates, but the fraction of their proposals that are hits outside a predefined set of plausible genes falls by 79\% to 83\%. The repeated-review results depend on these assumptions, which an LLM reviewer violates in our experiment.
\end{abstract}

\section{Introduction}

AI agents are increasingly used to propose experiments in chemistry, gene editing, perturbation screening, and protein design \citep{bran2024chemcrow,qu2024crisprgpt,roohani2025biodiscoveryagent,swanson2025virtual}. Before committing laboratory resources, a scientist often needs to decide which of these experiments are worth running. Their decisions provide feedback sooner and at lower cost than many assays. A model trained on past approvals could help review future proposals, but it is not clear whether reproducing a scientist's decisions is sufficient evidence that the model should make those decisions independently.

Consider two gene perturbations. The first is supported by existing biological knowledge but turns out to have no effect in the assay. The second has little apparent support but produces a hit. A reviewer relying on plausibility might approve the first and reject the second. An agent trained on these approvals would have an incentive to propose more experiments like the first, and a judgment model trained to imitate the reviewer could reproduce this preference even more consistently. This creates a problem for delegation criteria based on self-consistency. The simplest such criterion asks whether a model agrees with the scientist at least as often as two independent reviews of the same proposal agree. We call this criterion the \emph{agreement gate}. It may reward a model for reproducing the scientist's mistakes.

We study this problem using an idealized review process. With probability $\alpha$, a scientist reviews a proposal carefully and correctly determines whether it is a hit. Otherwise, they base their decision on a fixed plausibility judgment. We assume that reviews are independent conditional on the proposal and that $\alpha$ is constant. To assess decision quality, we use balanced accuracy against assay outcomes, which we call \emph{balanced validity}. It is the average of the fraction of hits accepted and the fraction of misses rejected. This choice matters because a rule that rejects every proposal can achieve high ordinary accuracy in a screen with few hits, but has balanced validity of only one half. Our main contributions are as follows.

\begin{itemize}[leftmargin=*,itemsep=1pt,topsep=2pt]
\item \textbf{Approval is a biased measure of experimental success.} The difference between the approval rate and hit rate depends on the relative frequencies of plausible misses and implausible hits. When $\alpha < 1/2$, a plausible miss is more likely to be approved than an implausible hit, which we call a surprising hit. We also characterize how training on approvals changes the parameters of a repeatedly retrained agent (Proposition~\ref{prop:decomp}, Lemma~\ref{lem:pull}).
\item \textbf{Agreement can select a worse decision rule.} When $\alpha < 1/2$, the optimal predictor of a scientist's approvals (the approval clone) agrees with the scientist more often than two of the scientist's own reviews agree, yet it has lower balanced validity than a single review. A perfect validator fails the agreement gate (Proposition~\ref{prop:gate}). We show that the false certification of the clone persists asymptotically under a published leave-one-reviewer-out test, even when it allows for differences in review cost (Corollary~\ref{cor:alt}).
\item \textbf{Repeated judgments can identify the hit rate without assays under specific assumptions.} When the only prior restriction on the careful-review rate is $\alpha < 1/2$, four reviews per proposal suffice, but three do not. Recording the initial plausibility judgment reduces the requirement to two reviews and removes the restriction on $\alpha$ (Theorem~\ref{thm:audit}, Proposition~\ref{prop:glance}). By auditing accepted and rejected proposals separately, we can also estimate a model's balanced validity. Both results depend on error-free careful review and cannot address systematic mistakes in that review process.
\end{itemize}

We evaluate these results retrospectively on four genome-wide CRISPR screens. Training on simulated approvals increases the overall hit rate but reduces the fraction of proposed experiments yielding hits outside a predefined annotation-based plausibility set by 79\% to 83\%. The set provides an operational measure of plausibility, not scientific novelty. Neither of the two validity-based audits grants autonomy to an approval clone in the tested simulations. We then examine the audits' performance near the delegation threshold, under violations of the review model, and relative to direct assays at matched cost (Section~\ref{sec:exp}). An experiment with an LLM reviewer reproduces the rejection of a perfect validator by the agreement gate but also illustrates why the audits' assumptions cannot be taken for granted. Finally, we evaluate the leave-one-reviewer-out test on simulated reviewer panels and examine how remembering earlier verdicts affects the accuracy and uncertainty of both audits.

\section{Related work}\label{sec:related}

\paragraph{Discovery agents and models of scientific judgment.} Recent agents can plan experiments in chemistry and gene editing \citep{bran2024chemcrow,qu2024crisprgpt}, design perturbation screens \citep{roohani2025biodiscoveryagent}, and carry out broader biomedical projects from hypothesis generation to analysis \citep{swanson2025virtual,ghareeb2026robin,huang2026biomni}. A number of these systems use learned judgments to evaluate proposals before execution. For example, Co-Scientist ranks hypotheses through tournaments \citep{gottweis2025coscientist}, and The AI Scientist uses an automated reviewer to score its own papers \citep{lu2026aiscientist}. Language models have also been trained to predict the relative performance of research ideas before either is implemented \citep{wen2025predicting}. Yet evaluations made in advance need not reflect the eventual value of a research project \citep{si2025ideas,si2025ideation}. Most work on experimental design for genetic screens uses assay outcomes as feedback \citep{mehrjou2022genedisco}. We instead consider what happens when a discovery agent learns from a scientist's decisions rather than the outcomes of experiments.

\paragraph{Evaluating judges through agreement.} Human preferences often serve as a reference for evaluating models and LLM judges \citep{chiang2024arena,tan2025judgebench}. The alternative annotator test formalizes this approach by comparing a model's agreement with a panel of annotators to that of a held-out human annotator, with an allowance for differences in annotation cost \citep{calderon2025alttest}. Other work identifies limitations of agreement-based evaluation. A judge no more accurate than the model it evaluates can save at most half of the ground-truth labels \citep{dorner2025limits}, and forced-choice ratings can select an inappropriate judge when an item admits several reasonable ratings \citep{guerdan2025indeterminacy}. We identify a distinct failure in settings with objective experimental outcomes. When a reviewer alternates between careful review and a plausibility check, agreement with their own repeated judgments can favor the plausibility check and rule out a perfectly accurate validator. To our knowledge, this combination of accepting the less valid rule and rejecting a perfect one has not been characterized in this literature. Corollary~\ref{cor:alt} establishes how the effect extends to the alternative annotator test.

\paragraph{Learning from approval and narrowing exploration.} A model trained on approvals may learn to give responses that users accept rather than responses that are correct \citep{sharma2024sycophancy,wen2025mislead}. When outcomes are only partially observable, such feedback can even reward deception \citep{lang2024deceive}. Repeatedly learning from a signal that a system itself influences can further separate that signal from the intended objective \citep{hardt2025performative,shumailov2024collapse}. Empirical audits also document failures of deployed agent systems \citep{cemri2025fail}. In scientific evaluation, grant reviewers tend to score highly novel proposals lower \citep{boudreau2016frontier}, and independent reviewers of the same grant application often agree little \citep{pier2018agreement}. At a broader scale, AI adoption in scientific research has been associated with greater individual output alongside a narrower range of research topics \citep{hao2026focus}. Our simulations examine a related narrowing within an individual agent's proposal distribution, using retrospective assay outcomes to distinguish changes in the overall hit rate from changes in the kinds of hits proposed.

\paragraph{Repeated judgments and latent-class identification.} Our approach draws on work on repeated noisy labels and latent-class identification \citep{dawid1979em,allman2009identifiability}. If there are no surprising hits, our approval-count distribution reduces to an endpoint-inflated binomial model \citep{tian2015eib,dupuy2017eib}. Introducing surprising hits gives a second nondeterministic class, with approval probability $\alpha$ rather than $1-\alpha$. The resulting structure makes four repeated reviews sufficient for identification, compared with seven for an unrestricted four-component binomial mixture \citep{teicher1963identifiability}. As in other latent-class models, an additional restriction is needed to resolve label switching \citep{ibrahim2019pairwise}.

The closest analysis of repeated model judgments is \citet{zhang2025betabinomial}, who identify a two-class binomial model from three LLM ratings per item and use an ordering restriction on the acceptance probabilities to distinguish the latent classes. Our model has four classes arising from the distinction between careful and plausibility-based review. We additionally show how recording the initial plausibility judgment reduces the necessary number of reviews to two. Their observation that repeated ratings from one LLM are strongly correlated, which motivates their beta-binomial model, is particularly relevant to our independence assumption (A1). We investigate related dependence in Section~\ref{sec:exp}.

Identification is not sufficient to establish that an audit-based delegation criterion is well calibrated, because a latent-class model can produce biased estimates even when its fit appears adequate \citep{vansmeden2016misfit}. We therefore also evaluate the audits empirically. Where some ground-truth labels are available, prediction-powered and active inference combine those labels with inexpensive predictions while maintaining valid uncertainty intervals \citep{angelopoulos2023ppi,zrnic2024active}. We address the complementary case where assay outcomes are unavailable, and compare our approach with direct assays when a cost-matched comparison is possible.

\section{Reviews, hits, and plausibility}\label{sec:model}

Let $P$ denote the distribution of experiments $x$ proposed by an agent, such as gene perturbations. Each proposed experiment has two binary attributes. The first is whether it is a hit according to the assay, and the second is whether it appears plausible on a quick review. These attributes define four mutually exclusive types with population proportions $\pi_\tau$, namely plausible hits ($\tF$), plausible misses ($\tW$), surprising hits ($\tS$), and implausible misses ($\tN$).

When a scientist reviews $x$, they conduct a careful review with probability $\alpha \in (0,1]$. In this case they approve the proposal if and only if it is a hit. Otherwise, they approve it if and only if it appears plausible. We refer to the careful-review probability as the scrutiny rate. We make three assumptions. Under (A1), reviews are independent conditional on $x$. Under (A2), $\alpha$ is constant across proposals and reviews. Under (A3), both review modes return their respective binary judgments without error. Consequently, the approval probability $a(x)$ is $1$, $1-\alpha$, $\alpha$, or $0$ for the four types, respectively.

We consider two observation settings. In (O1), the audit records only approvals and rejections. In (O2), it also records the initial plausibility judgment, $g(x) = \ind\{x \text{ looks plausible}\}$, for example by asking a reviewer to state a first impression before giving a final decision. In our simulations, the plausibility indicator itself is observed by the agent and used as $g$. In practice, a recorded plausibility feature may only approximate the reviewer's actual quick judgment.

We distinguish the true hit rate, $H = \pi_\tF + \pi_\tS$, from the expected approval rate, $A = \E[a(x)]$. The scientist's self-consistency is the probability that two independent reviews of the same proposal agree, $\SC = \E[a^2 + (1-a)^2]$. For a binary decision rule $m(x) \in \{0,1\}$, such as a learned judgment model, we define agreement with a fresh review as $\Agr(m) = \E[m a + (1-m)(1-a)]$. Its balanced validity is $\BV(m) = \tfrac12[\Prob(m=1 \mid \text{hit}) + \Prob(m=0 \mid \text{miss})]$. Unlike ordinary accuracy, balanced validity cannot be made arbitrarily high simply by rejecting everything in a low-hit-rate screen. Under our review model, the balanced validity of a single review is $\BV_{\mathrm{sci}} = \tfrac12[(\pi_\tF + \alpha\pi_\tS)/H + (\pi_\tN + \alpha\pi_\tW)/(1-H)]$.

\section{What approval measures and rewards}\label{sec:theory}

\begin{proposition}[Approval decomposition]\label{prop:decomp}
The approval rate satisfies $A = H + (1-\alpha)(\pi_\tW - \pi_\tS)$. For $\alpha < 1$, an alternative parameterization with $\alpha' = 1$ and hit rate $A$ induces the same distribution of single reviews. Consequently, any estimator of $H$ based on single reviews has expected absolute error of at least $(1-\alpha)\lvert \pi_\tW - \pi_\tS \rvert/2$ in at least one of these two settings.
\end{proposition}

The approval probability is $1-\alpha$ for a plausible miss but only $\alpha$ for a surprising hit. Thus, when $\alpha < 1/2$, optimizing approval rewards the miss more than the hit. The following lemma characterizes the effect of this discrepancy on an agent that repeatedly updates its proposal distribution using approvals instead of assay outcomes.

\begin{lemma}[Effect of retraining on approvals]\label{lem:pull}
Let the agent score proposals by $\langle\theta, \phi(x)\rangle$, sample proposals by reweighting a base distribution as a function of $\theta$ and $\phi(x)$, and refit its parameters using $T(\theta) = M(\theta)^{-1}\E_{P(\theta)}[\phi\, y]$, where $M(\theta) = \E_{P(\theta)}[\phi\phi^\top] + \lambda I$. Write $T_\alpha$ for the update using approvals and $T_1$ for the update using assay outcomes. Then $T_\alpha = T_1 + (1-\alpha)U$, where $U(\theta) = M(\theta)^{-1}\E_{P(\theta)}[\phi\,(\pi_\tW(\phi) - \pi_\tS(\phi))]$. If both maps are $\ell$-Lipschitz with $\ell < 1$, their fixed points satisfy $(1-\alpha)\lVert U(\theta_\alpha)\rVert/(1+\ell) \le \lVert \theta_\alpha - \theta_1 \rVert \le (1-\alpha)\lVert U(\theta_\alpha)\rVert/(1-\ell)$.
\end{lemma}

This result describes the difference between the fitted parameters, not the difference in the resulting hit rates. It also assumes a contraction. Our experiments use a standardized version of the proposal distribution (Appendix~\ref{app:alg}), for which we do not establish this condition.

\begin{proposition}[Failure of agreement-based delegation]\label{prop:gate}
Let $c = \ind\{a \ge 1/2\}$ clone the scientist's approvals and $v = \ind\{\text{hit}\}$ validate against the assay, with $0 < H < 1$ and $\pi_\tW + \pi_\tS > 0$. If $\alpha < 1/2$, then $\Agr(c) - \SC = \alpha(1-2\alpha)(\pi_\tW + \pi_\tS) > 0$ and $\Agr(v) - \SC = -(1-\alpha)(1-2\alpha)(\pi_\tW + \pi_\tS) < 0$, while $\BV(c) = \BV_{\mathrm{sci}} - \tfrac{\alpha}{2}[\pi_\tS/H + \pi_\tW/(1-H)] < \BV_{\mathrm{sci}} < \BV(v) = 1$. If $\alpha > 1/2$, then $c = v$.
\end{proposition}

If scrutiny occurs less than half the time, the most accurate approval predictor follows the plausibility judgment rather than the assay outcome. This is precisely the rule that the agreement gate certifies, even though a single review is more accurate against the assay. In contrast, the perfectly accurate validator fails. The same issue arises when several scientists independently follow the same review process, because agreement between two scientists then equals the expected repeat agreement of one scientist. Evaluating an LLM judge against independent human ratings can therefore suffer from the same problem. Agreement is an appropriate measure of how well a model reproduces preferences, but it need not establish correctness against an objective outcome \citep{tan2025judgebench}.

\paragraph{Leave-one-reviewer-out tests.} We next consider the alternative annotator test \citep{calderon2025alttest}, a formal approach to evaluating a potential replacement for human annotators. Suppose a panel of $J \ge 3$ reviewers independently evaluates every proposal once under (A1) to (A3), with a common scrutiny rate $\alpha$. For a decision rule $r$ and a held-out reviewer $j$, the procedure assigns two scores to each proposal. The first is the fraction of the remaining $J-1$ reviewers who agree with $r$, and the second is the fraction who agree with $j$. Let $d_j(r)$ be the probability that reviewer $j$ scores at least as high as $r$ minus the probability that $r$ scores at least as high as $j$. The test certifies $r$ against $j$ when $d_j(r)$ is statistically significantly below an allowance $\varepsilon \ge 0$, reflecting the lower cost of using a model. The rule passes overall if this holds for at least half of the reviewers.

\begin{corollary}[Leave-one-reviewer-out tests]\label{cor:alt}
Let $\alpha < 1/2$ and $\pi_\tW + \pi_\tS > 0$, let $B \sim \mathrm{Bin}(J-1, 1-\alpha)$, and let $\Delta_J(\alpha) = \Prob(B > \tfrac{J-1}{2}) - \Prob(B < \tfrac{J-1}{2})$, which is positive and equals $1-2\alpha$ when $J = 3$. For every reviewer $j$, $d_j(c) = -\alpha\,\Delta_J(\alpha)\,(\pi_\tW + \pi_\tS) < 0$ and $d_j(v) = (1-\alpha)\,\Delta_J(\alpha)\,(\pi_\tW + \pi_\tS) > 0$. As the number of proposals grows, the test therefore certifies the clone at every allowance $\varepsilon \ge 0$. It certifies the exact validator when $\varepsilon > (1-\alpha)\Delta_J(\alpha)(\pi_\tW + \pi_\tS)$ and rejects it when $\varepsilon$ is smaller. The clone scores at least as high as a held-out reviewer with higher probability than the validator does. When $J = 3$, $d_j(r) = \SC - \Agr(r)$ for both rules.
\end{corollary}

For three reviewers, the test statistic equals the negative of the agreement margin. A cost allowance can make it easier for a valid rule to pass, but it does not prevent the approval clone from being certified. Indeed, the statistic ranks the approval clone above the perfect validator at any allowance. The validator passes asymptotically if the allowance exceeds its population shortfall, which depends on the frequency of proposals for which plausibility and assay outcomes disagree. We apply the published procedure to simulated panels in Section~\ref{sec:exp}.

A more appropriate criterion, which we call the \emph{validity gate}, is whether the model's balanced validity is at least that of a single review, $\BV(m) \ge \BV_{\mathrm{sci}}$. The challenge is to estimate this quantity before assay results are available. We address that problem in the next section. Proofs are provided in Appendix~\ref{app:proofs}.

\section{Auditing validity with repeated reviews}\label{sec:audit}

Suppose each proposal in an audit is presented $k$ times, without notifying the reviewer that it is a repeat. Let $K$ denote the number of approvals, $p_j = \Prob(K = j)$, and $c_j = p_j/\binom{k}{j}$. A plausible miss has approval count $K \sim \mathrm{Bin}(k, 1-\alpha)$, whereas a surprising hit has $K \sim \mathrm{Bin}(k, \alpha)$. Since interchanging the two classes and replacing $\alpha$ with $1-\alpha$ leaves these distributions unchanged, it is not immediately clear whether approvals alone can identify the hit rate.

\begin{theorem}[Four reviews from counts alone]\label{thm:audit}
Assume (A1) to (A3) and (O1), with $\alpha < 1$.
(i) For every $k$, the parameter settings $(\alpha, \pi_\tF, \pi_\tW, \pi_\tS, \pi_\tN)$ and $(1-\alpha, \pi_\tF, \pi_\tS, \pi_\tW, \pi_\tN)$ induce the same distribution of $K$. Their hit rates differ by $\pi_\tW - \pi_\tS$.
(ii) Three reviews do not identify $H$, even when only the bound $\alpha < 1/2$ is known. The parameter settings $(\pi_\tF, \pi_\tW, \pi_\tS, \alpha) = (0.10, 0.40, 0.30, 0.30)$ and approximately $(0.158, 0.576, 0.014, 0.47)$ induce the same three-review distribution (using the exact fractions in Appendix~\ref{app:proofs}), but have hit rates $0.40$ and $809/4700 \approx 0.172$.
(iii) If $\alpha < 1/2$ and $\pi_\tW + \pi_\tS > 0$, four reviews identify every share and $\alpha$. With $u = c_2/(c_1 + c_3 + 2c_2)$, $\alpha = (1 - \sqrt{1-4u})/2$, $T = c_2/u^2$, and $D = (c_1 - c_3)/(u(2\alpha - 1))$, we have $\pi_\tW = (T+D)/2$, $\pi_\tS = (T-D)/2$, $\pi_\tF = p_4 - (1-\alpha)^4\pi_\tW - \alpha^4\pi_\tS$, and $H = \pi_\tF + \pi_\tS$.
\end{theorem}

\begin{proposition}[Two reviews with an observed plausibility judgment]\label{prop:glance}
Assume (A1) to (A3) and (O2), and let $Y_1, Y_2$ be two reviews of a proposal and $D_r = \ind\{Y_r \ne g(x)\}$. Then $\E[D_1] = \alpha(\pi_\tW + \pi_\tS)$ and $\E[D_1 D_2] = \alpha^2(\pi_\tW + \pi_\tS)$. If $\pi_\tW + \pi_\tS > 0$, then $\alpha = \E[D_1 D_2]/\E[D_1]$, $\pi_\tS = \E[(1-g)Y_1]/\alpha$, $\pi_\tW = \E[g(1-Y_1)]/\alpha$, $\pi_\tF = \E[g] - \pi_\tW$, and $H = \E[g] + \E[Y_1 - g]/\alpha$, with no bound on $\alpha$. If $\pi_\tW + \pi_\tS = 0$, then $H = \E[g]$.
\end{proposition}

The first part of Theorem~\ref{thm:audit} establishes a label-switching ambiguity. Even arbitrarily many reviews cannot distinguish the two parameterizations without further information. Knowing that $\alpha < 1/2$ selects the correct labeling, but three reviews still leave the hit rate unidentified. The fourth review provides the additional information needed to determine the parameters of this constrained mixture model. Observing the initial plausibility judgment resolves the label ambiguity directly and allows two reviews to identify the hit rate without restricting $\alpha$.

We refer to the estimator of Theorem~\ref{thm:audit} as the \emph{count-only audit}, because it uses only approval counts. We refer to the estimator of Proposition~\ref{prop:glance} as the \emph{observed-glance audit}, where the glance is our short name for the recorded initial plausibility judgment $g$.

\paragraph{Estimation and delegation.} Both estimators are smooth functions of sample moments in the interior of the identifiable parameter space. Their errors therefore decrease at rate $n^{-1/2}$ as the number $n$ of audited proposals increases. This requires the proportion of discordant proposals, $\pi_\tW + \pi_\tS$, to stay away from zero. The count-only estimator additionally becomes ill-conditioned as $\alpha$ approaches $1/2$. We use delta-method intervals for the hit rate.

To evaluate a decision rule $m$, we estimate the hit rates separately among proposals that it accepts and those that it rejects. These quantities determine its recall, specificity, and $\BV(m)$, and the fitted type proportions also determine $\BV_{\mathrm{sci}}$. We fit the count-only model separately in each stratum. For the observed-glance model, we instead fit the common $\alpha$ using all proposals, as justified by (A2). Applying the validity gate to these estimates gives an \emph{audit gate}. An audit gate grants autonomy if the 95\% bootstrap interval for $\BV(m) - \BV_{\mathrm{sci}}$ lies entirely above zero, denies it if the interval lies entirely below zero, and defers otherwise. It also defers if more than 10\% of bootstrap replicates are infeasible. Appendix~\ref{app:alg} specifies the treatment of boundary cases, including clipping stratum estimates to $[0,1]$. We evaluate the audit gates empirically because identification of the population quantity does not in itself guarantee calibration of finite-sample decisions.

\paragraph{Corrected training labels.} Four repeated reviews can also be used to construct labels $w_K$ for training the agent. At the true $\alpha$, we choose weights such that $\E_\alpha[w_K \mid \tau] = 1$ for hits and $0$ for misses. We set $w_0 = 0$ and $w_4 = 1$ and choose $(w_1, w_2, w_3)$ as the minimum-norm solution to the remaining two constraints. These weights are exactly unbiased when $\alpha$ is known. Plugging in an estimate of $\alpha$ from the same reviews need not preserve unbiasedness, and we measure the resulting bias in Section~\ref{sec:exp}.

\paragraph{Limits of repeated review.} Both identification results depend crucially on (A3). If a careful reviewer consistently assigns the wrong outcome to a particular experiment, repeated judgments cannot distinguish that error from a consistently correct assessment. Independent errors in careful review also invalidate the moment identities and can bias the estimates. Presenting repeated proposals without identifying them as such reduces the chance that reviewers change their behavior because they know they are being audited. It does not address deliberate manipulation of the reviewer or changes in the agent's proposal distribution.

\begin{figure}[t]
\centering
\includegraphics[width=\linewidth]{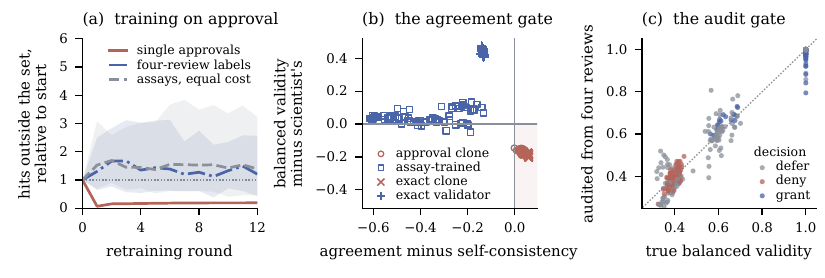}
\caption{\textbf{Training, agreement, and validity audits on four CRISPR screens.} (a) Fraction of proposals that are hits outside the predefined plausibility set on held-out genes, normalized to the fraction at round 0. Agents learn from single approvals, four-review corrected labels, or direct assays priced at ten reviews each, under the same review budget. Lines show the average across screens, and bands span the four screen-level results. (b) Agreement margin relative to the reviewer's self-consistency versus balanced validity relative to a single review on the enriched candidate lists. Each point represents one rule in one run, and the shaded region contains rules that pass the agreement gate despite being less valid than a single review. (c) Balanced validity estimated by the count-only audit versus true balanced validity, colored by the decision of the count-only gate.}
\label{fig:main}
\end{figure}

\section{Retrospective evidence on CRISPR screens}\label{sec:exp}

\paragraph{Screens and hit definitions.} We use four genome-wide CRISPR screens in primary human T cells distributed with BioDiscoveryAgent \citep{roohani2025biodiscoveryagent}. Three have published results and measure interferon-gamma production, interleukin-2 production \citep{schmidt2022crispr}, and proliferation under adenosine \citep{carnevale2022rasa2}. The fourth is an unpublished CRISPR activation screen of GD2-targeting CAR T cells, with sgRNA abundance measured after 22 days. The BioDiscoveryAgent paper describes the task as proliferation, while the accompanying task file describes it as resistance to exhaustion. We define hits according to the released hit lists, without changing their thresholds (Appendix~\ref{app:data} documents the files, directions of effect, and effective cutoffs). The screens contain between 18{,}418 and 18{,}939 genes and between 149 and 943 hits.

We operationalize plausibility using Gene Ontology biological-process annotations \citep{go2026}. A gene is deemed plausible if any of its annotated processes matches a phenotype keyword specified in advance from the screen's task description. We use the term surprising hit for a measured hit that falls outside this predefined set. This definition is operational. Gene Ontology is an open-world resource, and the absence of a matching annotation does not establish that a gene's role was unknown, unexpected to scientists, or especially valuable. Genes inside the plausibility set are 1.2 to 3.1 times as likely to be hits as other genes, although hits outside the set outnumber those inside it by factors of 7 to 18. Each agent and judgment model receives an intercept, the plausibility indicator, annotation count, and indicators for 819 Gene Ontology terms. Unless otherwise specified, reviews use $\alpha = 0.3$, and results are based on 20 seeded runs per screen evaluated on held-out genes.

\paragraph{How approval feedback changes the proposals.} We first investigate how the choice of training feedback affects an agent's exploration over time. The agent samples genes from a distribution that favors higher standardized linear scores, then refits its parameters using damped ridge regression for 12 rounds. Each round has the same budget, which buys 1{,}000 single approvals, 100 assays at an assumed cost of ten reviews each, or 250 proposals each reviewed four times and labeled using the correction described in Section~\ref{sec:audit}.

Agents trained on single approvals increase their expected approval rate from between 0.03 and 0.05 to between 0.56 and 0.64. Their overall hit rates also improve on all four screens, reaching 0.023 to 0.152 on the held-out genes. At the same time, the fraction of proposals that yield hits outside the plausibility set declines by 79\% to 83\% (Figure~\ref{fig:main}a). By the end of training, 84\% to 95\% of their hits come from within the predefined plausibility set, compared with only 5\% to 13\% initially.

At the same review budget, agents trained on four-review corrected labels end with between 0.42 and 2.57 times their initial fraction of proposals yielding hits outside the plausibility set. Agents trained on single approvals end with only 0.17 to 0.21 times theirs. Plausible misses account for 71\% to 77\% of proposals under approval training but no more than 38\% under four-review training (Table~\ref{tab:loop}). In paired runs, approval-trained agents propose a smaller fraction of hits outside the set than four-review-trained agents in 65\% to 95\% of runs on each screen. They also propose a smaller fraction than agents trained on assays at a cost of two reviews per assay in 70\% to 100\% of runs (Table~\ref{tab:paired}). At this lower assay cost, the held-out hit rates range from 0.012 to 0.165, compared with 0.023 to 0.152 for approval training, while the fraction of proposals yielding hits outside the set ranges from 0.55 to 4.38 times its initial value. These results illustrate how training on approvals can improve the aggregate hit rate while substantially changing the kinds of hits an agent finds.

The expected approval rate of the approval-trained agents exceeds their actual hit rate by 0.49 to 0.54. Auditing 1{,}000 of their proposals with four reviews each estimates the true hit rate with mean absolute errors between 0.020 and 0.028, and the corresponding 95\% intervals contain the true rate in 90\% to 100\% of runs.

\paragraph{Delegation based on agreement versus validity.} We evaluate the agreement gate and both audit gates on two types of candidate list. Our enriched lists include every plausible or hit gene and an equal number of other genes. This is a deliberate stress test, because constructing the lists requires retrospective assay outcomes. We also use the full pool of held-out genes, which does not require knowing the outcomes to construct. In the latter setting, models are refit on 3{,}000 randomly selected training genes, so both training and evaluation composition differ between the two settings.

The learned approval clone is a model trained on single reviews, with a decision threshold of $1/2$. The assay-trained validator uses a threshold chosen on a validation split to maximize balanced validity. We also evaluate two reference rules, the exact clone $c$ and the exact validator $v$ of Proposition~\ref{prop:gate}. We score all rules on held-out candidates, with four additional reviews per candidate for the count-only audit and two for the observed-glance audit.

On the enriched lists, two simulated independent reviews of the same proposal agree with probability 0.79 to 0.80. A single review has balanced validity of 0.54 to 0.59. The learned approval clone passes the agreement gate in 79 of 80 runs, yet its balanced validity is only 0.37 to 0.42. Its decisions explain the discrepancy. It approves 82\% to 87\% of plausible misses but at most 0.3\% of hits outside the plausibility set. The assay-trained validator is more valid than a single review in 74 of 80 runs but fails the agreement gate in all 80. Even the exact validator, which is perfectly accurate, fails in every run (Figure~\ref{fig:main}b).

Neither audit gate grants autonomy to either clone. With four reviews per candidate, the count-only gate denies the learned approval clone in 46 of 80 runs and defers in the remaining 34. It grants autonomy to the exact validator in 47 runs. Using only two reviews, the observed-glance gate denies the learned approval clone in 78 runs and the exact clone in all 80, while granting autonomy to the exact validator in 68. When evaluating the assay-trained validator, whose balanced validity is closer to that of a single review, both gates usually defer, in 65 and 66 runs respectively (Figure~\ref{fig:main}c and Tables~\ref{tab:gatesmain} and~\ref{tab:gates}).

The pattern is similar on the full held-out gene pool, but the agreement differences are smaller. Again, the exact clone passes the agreement gate in all 80 runs and the exact validator fails in all 80. However, the exact clone's agreement margin falls to between 0.006 and 0.011, and the learned approval clone passes in only 26 runs. Neither audit gate grants autonomy to a clone or to the assay-trained validator. On the full pool, that validator is less valid than a single review in 76 runs. The observed-glance and count-only gates grant autonomy to the exact validator in 64 and 52 runs, respectively.

These findings are not specific to $\alpha = 0.3$. Across scrutiny rates of 0.1, 0.2, and 0.4, the learned approval clone passes the agreement gate in 232 of 240 runs despite being less valid than a single review in every run. The exact validator fails in all 240 runs. At $\alpha = 0.6$, the exact clone and exact validator coincide in all 80 runs, as Proposition~\ref{prop:gate} predicts (Table~\ref{tab:sweep}).

\begin{table}[t]
\centering
\small
\caption{Delegation decisions across four screens (80 runs per candidate-list setting). Agreement and Valid count runs that pass the agreement gate and runs in which the rule's true balanced validity is at least that of a single review, respectively. The count-only (four reviews) and observed-glance (two reviews) columns report grants, denials, and deferrals, in that order.}
\label{tab:gatesmain}
\resizebox{\linewidth}{!}{%
\begin{tabular}{@{}lcccccccc@{}}
\toprule
 & \multicolumn{4}{c}{Enriched candidate lists} & \multicolumn{4}{c}{Full held-out pool} \\
\cmidrule(lr){2-5}\cmidrule(lr){6-9}
Rule & Agreement & Valid & Count-only & Glance & Agreement & Valid & Count-only & Glance \\
\midrule
Approval clone & 79 & 0 & 0/46/34 & 0/78/2 & 26 & 0 & 0/42/38 & 0/74/6 \\
Assay-trained validator & 0 & 74 & 15/0/65 & 9/5/66 & 0 & 4 & 0/29/51 & 0/52/28 \\
Exact clone & 80 & 0 & 0/41/39 & 0/80/0 & 80 & 0 & 0/50/30 & 0/80/0 \\
Exact validator & 0 & 80 & 47/0/33 & 68/0/12 & 0 & 80 & 52/0/28 & 64/0/16 \\
\bottomrule
\end{tabular}}
\end{table}

\paragraph{Audit accuracy and sensitivity to review assumptions.} We first measure how accurately the count-only audit estimates hit rates under the specified review process. Using the pooled candidate-list proportions, the 95\% delta-method intervals achieve 94.6\% to 95.3\% coverage when an audit includes at least 1{,}000 proposals and $\alpha \le 0.3$. Identification becomes less stable near $\alpha = 1/2$. At $\alpha = 0.4$, the interval is undefined in 35\%, 20\%, and 6\% of audits with 250, 1{,}000, and 4{,}000 proposals, respectively.

We also examine violations of the assumptions. If the scrutiny rate exceeds one half, the estimator selects the wrong labeling, returning a hit rate of 0.28 rather than 0.24. Allowing scrutiny rates to vary across proposals introduces biases of +0.008 to +0.016 (Table~\ref{tab:departures}). Errors in careful review have greater consequences in the settings we examine. If these reviews independently err on 5\% or 10\% of presentations, the biases increase to +0.062 and +0.120, respectively.

\begin{figure}[t]
\centering
\includegraphics[width=\linewidth]{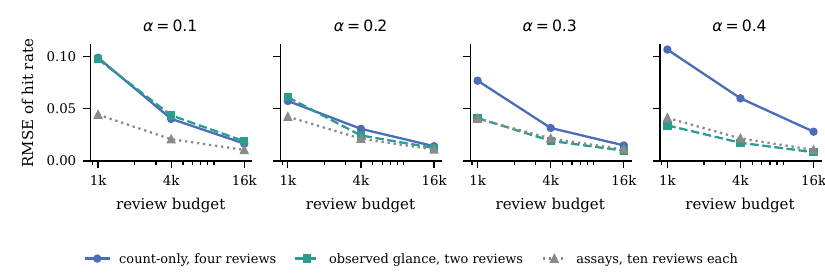}
\caption{\textbf{Hit-rate estimation at matched cost.} Root mean squared error by review budget using pooled candidate-list proportions. We compare the count-only audit (four reviews per proposal), the observed-glance audit (two reviews), and direct assays at an assumed cost of ten reviews each. Results are based on 500 audits per point (see Table~\ref{tab:costmain} for estimates and coverage). Direct assays are at least as precise as the count-only audit in all settings, and the observed-glance audit matches or improves on assays only at scrutiny rates of 0.3 or higher.}
\label{fig:cost}
\end{figure}

\paragraph{Comparison with assays at matched cost.} Even when the review assumptions hold, estimating the hit rate indirectly has a cost in statistical precision. Assuming each assay costs ten reviews, direct assays have lower root mean squared error than the count-only audit at every budget and scrutiny rate tested. For example, at a budget of 4{,}000 reviews and $\alpha = 0.3$, the errors are 0.021 for direct assays and 0.032 for the count-only audit. The observed-glance audit achieves an error of 0.019 in the same setting, but at $\alpha = 0.1$ its error increases to 0.044, compared with 0.021 for assays. Its advantage over direct assays appears only at scrutiny rates of 0.3 or higher in our experiments (Figure~\ref{fig:cost} and Table~\ref{tab:costmain}). Thus, repeated-review audits are most relevant when assays are unavailable, delayed, or substantially more expensive than reviews.

For the corrected training labels, we separately measure the effect of estimating $\alpha$ rather than supplying its true value. At the training budget of 250 proposals reviewed four times, the mean estimated hit rate differs from the realized rate by $-0.005$ to $+0.002$ on average, with standard deviations between 0.05 and 0.08. When the estimate of $\alpha$ is undefined, the procedure substitutes a preset value (Appendix~\ref{app:alg}), which happens in 0.2\% to 34.5\% of rounds.

\paragraph{Calibration near the delegation threshold.} We construct decision rules with balanced validity close to that of a single review by following the exact validator on a randomly selected fraction of candidates and the exact clone on the remaining candidates. We choose this fraction to target a given value of $\BV(m) - \BV_{\mathrm{sci}}$. Each rule is audited 50 times under each of four reviewer models, namely the specified model, heterogeneous scrutiny rates, independent errors in careful review, and persistent errors on 5\% of proposals. Across four screens, this gives 200 audits per reviewer model and target.

Classifying rules by their actual validity gaps before pooling, we find that the count-only and observed-glance gates grant autonomy incorrectly in 10 of 2{,}100 and 9 of 2{,}100 audits, respectively (0.5\% and 0.4\%, with upper limits of the 95\% Wilson intervals at 0.9\% and 0.8\%). These pooled frequencies are descriptive, not error bounds. For example, the count-only gate incorrectly grants autonomy in 2 of 50 audits on IFN-$\gamma$ at a true validity gap of $-0.013$, and the observed-glance gate does so in 3 of 50 audits on IL-2 at a gap of $-0.018$.

Both gates are conservative near the threshold, often deferring even when the true validity gap is positive. Under the exact review model, they grant autonomy in only 10\% and 14\% of audits of rules that exceed the scientist's validity by at least 0.03. Persistent reviewer errors also lead the observed-glance gate to deny autonomy in 60 of 550 audits of rules that are truly more valid than a single review (Tables~\ref{tab:calibsum} to~\ref{tab:calibb}).

\paragraph{An LLM reviewer.} Our simulations assume that a reviewer alternates between two distinct, error-free review modes. To examine how the findings relate to an actual LLM reviewer, we run the open model \texttt{qwen3.5:9b} locally on a stratified sample of 768 genes from the four screens (Appendix~\ref{app:alg}). Each gene receives one first-impression judgment at temperature 0 and four separate requests for a review at temperature 0.8. All 3{,}840 responses could be parsed as yes or no. The reviewer approves plausible misses more often than hits outside the plausibility set in every screen (0.535 versus 0.430 when pooled across screens). Averaging the approval-rate contrasts across the four gene types, plausibility is associated with a 0.17 increase in approval probability, whereas being a hit is associated with an increase of only 0.06 (Tables~\ref{tab:llm} and~\ref{tab:llmscreen}).

The model's first impressions agree with its subsequent reviews 71\% of the time, exceeding the 68\% agreement between the six pairs of repeated reviews per gene. Its first impressions therefore pass the agreement gate. The exact validator, with agreement of 53\%, does not. However, the first-impression judgments also have higher balanced validity than the repeated reviews (0.57 compared with 0.53). In this experiment, the observed failure of agreement-based evaluation is therefore the rejection of a perfectly accurate validator, not the certification of a less valid clone.

Unlike the idealized reviewer, the LLM does not reliably distinguish hits from misses even under the experimental-review prompt, violating the assumptions required for identification. The count-only audit estimates a hit rate of 0.36, compared with the true rate of 0.48. The observed-glance estimate of 0.47 is close to the true rate, but so is the raw approval rate (0.47) in this deliberately balanced sample. The match is therefore not evidence of identification under the misspecified model. The findings concern this particular LLM reviewer, rather than human scientists or other LLMs.

\begin{table}[t]
\centering
\small
\caption{Approval rates of the LLM reviewer by gene type, over four reviews and one first impression per gene.}
\label{tab:llm}
\begin{tabular}{@{}lcc@{}}
\toprule
Gene type & Reviews & First impression \\
\midrule
Plausible hits & 0.586 & 0.696 \\
Plausible misses & 0.535 & 0.490 \\
Hits outside the set & 0.430 & 0.395 \\
Implausible misses & 0.357 & 0.285 \\
\bottomrule
\end{tabular}
\end{table}

\paragraph{Repeated human judgments.} Because our simulated review process satisfies (A1) and (A2) by construction, we also examine how human judgments change when an item is presented twice. For this analysis, we use the Microsoft Translator human parity release \citep{hassan2018parity}, in which crowd annotators score machine and human translations on a scale from 0 to 100. Some translations were presented twice to the same annotator within one session, and both presentation times were recorded (Appendix~\ref{app:data}). The release contains 51{,}174 judgments from 92 annotators evaluating nine translation systems, including 6{,}474 pairs of repeat judgments. The middle 50\% of these pairs are separated by 10 to 18 minutes. We convert the scores to binary acceptance decisions at cutoffs between 50 and 80 (Table~\ref{tab:repeat}).

Across all cutoffs, acceptance rates on the first and second presentations differ by no more than 0.006, and an exact test of equal rates based on the discordant pairs yields $p \ge 0.23$. Kendall's $\tau$ between the time between presentations and whether the judgments agree ranges from $-0.032$ to $+0.027$. The 83 pairs separated by less than five minutes show higher agreement than pairs separated by 10 to 20 minutes (0.964 versus 0.874 at the lowest cutoff). For gaps between 5 and 20 minutes, we find no clear association between the time gap and agreement. These observations provide some evidence against a substantial order effect or a strong time-dependent memory effect within the observed sessions. They do not establish independence conditional on the item or a constant scrutiny rate, and they cannot address the effect of spacing reviews several days apart.

If we additionally impose the three-type version of our model, excluding surprising hits, the repeated-judgment distribution constrains the share of acceptable translations more tightly than single judgments alone. Across cutoffs, the upper bound is 0.08 to 0.11 below the acceptance rate (for example, $0.44$ rather than $0.55$ at cutoff 70), while the lower bound remains zero (Appendix~\ref{app:data}). Repeat agreement is 0.83 to 0.88. These translation data contain neither a third presentation nor ground-truth outcomes, so they illustrate features of repeated judgments and the implications of the restricted model. They do not validate the biological audits.

\begin{table}[t]
\centering
\small
\caption{Repeated human judgments at different acceptance cutoffs (6{,}474 pairs from 92 annotators). We report acceptance on each presentation, repeat agreement, the exact paired test of equal acceptance rates, Kendall's $\tau$ between the time gap in minutes and agreement, the pooled acceptance rate, and the model-based upper bound on the share of acceptable translations under (A1) to (A3) with no surprising hits.}
\label{tab:repeat}
\begin{tabular}{@{}lccccccc@{}}
\toprule
Cutoff & Accept, first & Accept, second & Agreement & Order $p$ & Gap $\tau$ & Acceptance & Upper bound \\
\midrule
$\ge 50$ & 0.759 & 0.761 & 0.884 & 0.80 & $-0.032$ & 0.760 & 0.684 \\
$\ge 60$ & 0.668 & 0.674 & 0.860 & 0.23 & $-0.009$ & 0.671 & 0.582 \\
$\ge 70$ & 0.550 & 0.546 & 0.825 & 0.48 & $+0.004$ & 0.548 & 0.439 \\
$\ge 80$ & 0.290 & 0.295 & 0.861 & 0.32 & $+0.027$ & 0.292 & 0.215 \\
\bottomrule
\end{tabular}
\end{table}

\paragraph{Sensitivity to the definition of plausibility.} We repeat the experiments with two alternative plausibility definitions. The first uses annotations from the December 2021 Gene Ontology release, which predates the published screens, and the second uses any annotation to an immune system process. These alternatives still yield reductions of 76\% to 82\% and 69\% to 73\%, respectively, in the fraction of proposals yielding hits outside the plausibility set under approval training. Under each definition, the learned approval clone passes the agreement gate in all 80 runs and never exceeds the balanced validity of a single review. The exact validator fails the agreement gate in every run (Table~\ref{tab:robust}).

\paragraph{Evaluation of the alternative annotator test.} We apply the published alternative annotator test \citep{calderon2025alttest} to panels of three or five simulated reviewers, each judging 100 proposals once. For each setting, we simulate 2{,}000 panels and use the paired $t$-test, false-discovery correction at 0.05, and requirement that a rule pass against at least half of the reviewers, as in the original procedure (Appendix~\ref{app:ext}).

The exact approval clone passes in every simulated panel, at all tested allowances and in all settings. On the enriched lists, with three reviewers and $\alpha = 0.3$, the exact validator's population shortfall relative to a held-out reviewer is 0.135. The validator passes in 0\%, 4\%, and 30\% of panels at allowances of 0.1, 0.15, and 0.2, respectively. The latter two allowances exceed the population shortfall, but with only 100 proposals the test seldom establishes a sufficient margin. At $\alpha = 0.1$, the shortfall grows to 0.347 and no panel certifies the validator at any tested allowance. On the full pool, only 7\% of proposals are discordant, and the shortfall at $\alpha = 0.3$ is smaller (0.019 with three reviewers). There the exact validator passes in at least 91\% of panels (Table~\ref{tab:alt}).

Across settings, the test's advantage probability is 0.022 to 0.409 higher for the exact clone than for the exact validator. A cost allowance may therefore avoid incorrectly rejecting the perfect validator when discordant proposals are uncommon, but it does not distinguish the clone from the validator or prevent the clone from passing.

\paragraph{Dependence between repeated judgments.} Repeated reviews may not be independent if the reviewer remembers a previous decision. To examine one form of this dependence, we simulate a reviewer who copies the preceding verdict on a proposal with probability $\rho$ and otherwise provides a fresh review. We use the pooled candidate-list proportions, a true scrutiny rate of $\alpha = 0.3$, and 4{,}000 proposals per audit (400 audits per setting).

At copy probabilities of 0.05, 0.1, and 0.2, the biases in the count-only hit-rate estimates are $+0.002$, $+0.004$, and $+0.009$, respectively. The corresponding biases for the observed-glance estimator are $+0.005$, $+0.008$, and $+0.014$. Copying produces more agreements between two verdicts on a discordant proposal, which the observed-glance estimator interprets as an increased probability of careful review. It estimates the scrutiny rate as $\rho + (1-\rho)\alpha$ rather than $\alpha$. The resulting hit-rate bias depends on $\pi_\tW - \pi_\tS$, which is small in these candidate lists (Appendix~\ref{app:ext}). For a copy probability of 0.1, the observed-glance estimate of scrutiny rises to 0.37, whereas the count-only estimate matches the true value of 0.30 to two decimals.

Even these relatively small biases affect interval coverage. At copy probabilities of 0.1 and 0.2, the count-only 95\% intervals cover the true hit rate in 96\% and 91\% of audits, compared with 95\% when there is no copying. For the observed-glance audit, coverage falls from 96\% with independent reviews to 88\% and 70\%, respectively (Table~\ref{tab:memory}). Under this dependence model, spacing repeated reviews to reduce recall of previous decisions is particularly important for uncertainty quantification and for the two-review audit.

\section{Implications for discovery agents}

The principal implication of our results is that agreement with a reviewer and accuracy against an experimental outcome are different criteria for delegation. A model may reproduce the most typical review decision while discarding the information obtained when the scientist examines a proposal more carefully. A cost allowance in a leave-one-reviewer-out test makes it easier for the accurate decision rule to pass but does not prevent certification of the approval clone. Where discovery rather than preference reproduction is the objective, agreement alone is therefore inadequate evidence of readiness for autonomy.

If assay outcomes are unavailable, our results suggest recording the initial plausibility judgment as part of the review process. Under the proposed model, this extra observation reduces the number of reviews needed to identify balanced validity from four to two and removes the restriction on the scrutiny rate. It also produces more decisive delegation decisions in our simulations of approval clones and perfect validators. This recommendation is conditional on careful reviews actually being informative about experimental outcomes in the manner assumed in (A3). In our LLM experiment, that assumption does not hold. Independence is also important, so repeated judgments should be elicited in a way that discourages recall of earlier decisions.

When direct assays are affordable, they remain the preferable source of evidence. Even at ten reviews per assay, they provide more precise estimates of the hit rate than the count-only audit in all settings tested, and outperform the observed-glance audit at lower scrutiny rates. Repeated-review audits are not a substitute for the eventual experimental validation of a biological hypothesis. Their potential value lies in assessing decision quality during the period before reliable outcomes become available.

\section{Limitations and scope}

Our analysis relies on a simplified review process. The simulated reviewers satisfy (A1) to (A3) by construction, so the CRISPR simulations establish consequences of the model rather than its accuracy as a description of real scientists. The repeated human judgments concern translation, not biology, and have only two presentations per item and no ground-truth labels. They offer limited evidence about order and time-gap effects and do not establish either conditional independence or a constant scrutiny rate. The audit identities require error-free careful reviews, cannot detect persistent errors, and can be biased by independent mistakes. The observed-glance audit additionally requires access to the reviewer's own initial judgment, and an annotation-based plausibility indicator is only a proxy for that judgment.

Several features of the experiments limit their interpretation. Our definition of plausibility is based on annotation keywords, so hits outside that set cannot be assumed to be novel or of greater scientific value. The enriched candidate lists rely on retrospective knowledge of the outcomes, and the fourth CRISPR screen is unpublished. Our agents are linear proposal models, not autonomous LLM discovery agents, and the assay-to-review cost ratio is assumed rather than measured. The experiment with remembered verdicts examines one simple dependence mechanism at a particular set of type proportions. Our leave-one-reviewer-out analysis assumes a common review process and scrutiny rate across reviewers. Finally, the LLM study uses one open 9B model, one pair of prompts, and a stratified candidate list. Its results cannot be generalized to other reviewers without evidence.

A necessary next step is to collect repeated judgments from domain scientists or biological discovery agents on proposals for which retrospective assay outcomes are available but hidden from the reviewers. These data would directly test how scrutiny varies across reviewers and proposals, whether careful review makes persistent mistakes, and whether previous judgments influence subsequent decisions. They would also enable a more realistic assessment of whether review-based audits can support delegation before new assay results become available.

\bibliographystyle{plainnat}
\bibliography{refs}

\section*{Disclosure of funding}
This work received no external funding.

\section*{Use of AI assistants}
Generative AI tools were used to support manuscript drafting, revision, and proof checking. The author retains full responsibility for the accuracy and integrity of the work.

\appendix

\section{Proofs}\label{app:proofs}

\paragraph{Proposition~\ref{prop:decomp}.} Using the four approval probabilities, $A = \pi_\tF + (1-\alpha)\pi_\tW + \alpha\pi_\tS = H + (1-\alpha)\pi_\tW - (1-\alpha)\pi_\tS$.

Construct an alternative parameterization, which belongs to the parameter space because $\alpha' = 1 \in (0,1]$, by keeping the features, including the glance verdict $g$ when it is recorded, and the proposal distribution, and assigning the hit label with probability $\bar a(\phi) = \E[a(x) \mid \phi]$ given its features $\phi$. Determine its type using $g$ and the new label, so that it is a plausible hit, a plausible miss, a surprising hit, or an implausible miss according to the definitions. With $\alpha' = 1$ every review approves exactly the hits, so a single review approves with probability $\bar a(\phi)$ in both settings. Thus the observed feature-approval pairs have the same distribution, and the alternative parameterization has hit rate $A$.

Any estimator $\hat H$ therefore has the same distribution in both settings, and $\E\lvert \hat H - H\rvert + \E\lvert \hat H - A\rvert \ge \lvert A - H \rvert = (1-\alpha)\lvert \pi_\tW - \pi_\tS\rvert$, so at least one of the expected absolute errors is at least half this difference.

\paragraph{Lemma~\ref{lem:pull}.} The objective is strictly convex because $M(\theta)$ is positive definite, and its minimizer is $M(\theta)^{-1}\E_{P(\theta)}[\phi\, y]$. Reweighting the proposal distribution by a function of $\theta$ and $\phi$ leaves the conditional type proportions given $\phi$ unchanged, so the tower property gives $\E[y \mid \phi] = \pi_\tF(\phi) + (1-\alpha)\pi_\tW(\phi) + \alpha\pi_\tS(\phi) = h(\phi) + (1-\alpha)(\pi_\tW(\phi) - \pi_\tS(\phi))$ under approvals, with hit probability $h = \pi_\tF + \pi_\tS$, and $\E[y \mid \phi] = h(\phi)$ under assays. Subtracting gives $T_\alpha = T_1 + (1-\alpha)U$.

The Banach fixed-point theorem gives unique fixed points, and the fixed-point equations give $\theta_\alpha - \theta_1 = T_1(\theta_\alpha) - T_1(\theta_1) + (1-\alpha)U(\theta_\alpha)$. Applying the triangle inequality and Lipschitz condition gives $\lVert\theta_\alpha - \theta_1\rVert \le \ell\lVert\theta_\alpha - \theta_1\rVert + (1-\alpha)\lVert U(\theta_\alpha)\rVert$, which yields the upper bound. Applying the inequalities after rearranging gives $(1-\alpha)\lVert U(\theta_\alpha)\rVert \le (1+\ell)\lVert\theta_\alpha - \theta_1\rVert$, which is the lower bound.

\paragraph{Proposition~\ref{prop:gate}.} For types $\tF$ and $\tN$, $a \in \{0, 1\}$, so independent reviews always agree, and $c$ and $v$ agree with every review.

A plausible miss has $a = 1-\alpha$ and a surprising hit $a = \alpha$, and each has repeat-agreement probability $\alpha^2 + (1-\alpha)^2$. If $\alpha < 1/2$, then $c$ approves plausible misses and rejects surprising hits, agreeing with a review with probability $1-\alpha$ on both, while $v$ rejects plausible misses and approves surprising hits, agreeing with probability $\alpha$ on both. Hence $\Agr(c) - \SC = (\pi_\tW + \pi_\tS)[(1-\alpha) - \alpha^2 - (1-\alpha)^2] = \alpha(1-2\alpha)(\pi_\tW + \pi_\tS)$ and $\Agr(v) - \SC = (\pi_\tW + \pi_\tS)[\alpha - \alpha^2 - (1-\alpha)^2] = -(1-\alpha)(1-2\alpha)(\pi_\tW + \pi_\tS)$.

The clone approves exactly the plausible proposals, so its recall is $\pi_\tF/H$ and its specificity $\pi_\tN/(1-H)$, which gives the stated difference from $\BV_{\mathrm{sci}}$. That gap is positive because $\alpha > 0$ and $\pi_\tW + \pi_\tS > 0$, and $\BV_{\mathrm{sci}} < 1$ for the same reason. In contrast, $v$ has recall and specificity $1$. If $\alpha > 1/2$, then $a \ge 1/2$ exactly on the hits, so $c = v$.

\paragraph{Corollary~\ref{cor:alt}.} Fix a held-out reviewer $j$. On plausible hits and implausible misses, every reviewer and both rules give the same verdict, so the two scores tie and contribute nothing to $d_j$.

For a plausible miss or a surprising hit, call the verdict of the quick check the glance verdict and the opposite verdict the assay verdict. Each reviewer gives the glance verdict with probability $1-\alpha$, independently of the others, so the number $B$ of the other $J-1$ reviewers who give it is $\mathrm{Bin}(J-1, 1-\alpha)$ and is independent of the verdict of $j$.

The clone always gives the glance verdict and scores $B/(J-1)$. If $j$ gives the same verdict, the scores tie. If $j$ gives the assay verdict, which has probability $\alpha$, then $j$ scores $1 - B/(J-1)$, so $j$ scores at least as high as the clone when $B \le (J-1)/2$ and the clone scores at least as high as $j$ when $B \ge (J-1)/2$. Hence $d_j(c) = \alpha(\pi_\tW + \pi_\tS)[\Prob(B < \tfrac{J-1}{2}) - \Prob(B > \tfrac{J-1}{2})] = -\alpha\Delta_J(\alpha)(\pi_\tW + \pi_\tS)$.

The validator always gives the assay verdict and scores $1 - B/(J-1)$. It ties with $j$ when $j$ gives the assay verdict. When $j$ gives the glance verdict, which has probability $1-\alpha$, the roles above are exchanged, so $d_j(v) = (1-\alpha)\Delta_J(\alpha)(\pi_\tW + \pi_\tS)$.

Because $1 - \alpha > 1/2$, $\Prob(B = b) > \Prob(B = J-1-b)$ for every $b > (J-1)/2$, so $\Delta_J(\alpha) > 0$, and $\Delta_3(\alpha) = (1-\alpha)^2 - \alpha^2 = 1-2\alpha$. As the number of proposals increases, the paired test of reviewer $j$ rejects its null with probability tending to one when $d_j(r) < \varepsilon$ and with probability tending to zero when $d_j(r) > \varepsilon$, and $d_j(r)$ is the same for every $j$, which gives the statements about certification.

The clone scores at least as high as $j$ with probability $1 - \alpha(\pi_\tW + \pi_\tS)\Prob(B < \tfrac{J-1}{2})$ and the validator with probability $1 - (1-\alpha)(\pi_\tW + \pi_\tS)\Prob(B > \tfrac{J-1}{2})$. The first is larger because $\alpha < 1-\alpha$ and $\Prob(B < \tfrac{J-1}{2}) < \Prob(B > \tfrac{J-1}{2})$. For $J = 3$ the two differences are $-\alpha(1-2\alpha)(\pi_\tW + \pi_\tS)$ and $(1-\alpha)(1-2\alpha)(\pi_\tW + \pi_\tS)$, which equal $\SC - \Agr(c)$ and $\SC - \Agr(v)$ by Proposition~\ref{prop:gate}.

\paragraph{Theorem~\ref{thm:audit}.} (i) A plausible miss at scrutiny rate $\alpha$ gives $\mathrm{Bin}(k, 1-\alpha)$, which is the law of a surprising hit under scrutiny $1-\alpha$, and the same holds with the roles exchanged, while plausible hits and implausible misses give $K = k$ and $K = 0$ in both parameterizations.

(ii) For $k = 3$, $c_1 = \alpha(1-\alpha)[\alpha\pi_\tW + (1-\alpha)\pi_\tS]$ and $c_2 = \alpha(1-\alpha)[(1-\alpha)\pi_\tW + \alpha\pi_\tS]$. For any $\alpha' \in (0,1)$ with $\alpha' \ne 1/2$ these two equations have a unique solution $(\pi'_\tW, \pi'_\tS)$, and $\pi'_\tF = p_3 - (1-\alpha')^3\pi'_\tW - \alpha'^3\pi'_\tS$ and $\pi'_\tN = 1 - \pi'_\tF - \pi'_\tW - \pi'_\tS$ then reproduce $p_0$ through $p_3$. The shares move continuously with $\alpha'$ and stay nonnegative near $\alpha$ whenever all four shares are positive, so an interval of parameterizations induces the same distribution, and the hit rate varies along it.

At $\alpha' = 47/100$, the second parameterization in the theorem is exactly
\[(\pi'_\tF, \pi'_\tW, \pi'_\tS, \pi'_\tN) = (39377/249100,\ 1435/2491,\ 35/2491,\ 62723/249100).\] Substitution verifies that both settings give $(p_0, p_1, p_2, p_3) = (0.3137, 0.2079, 0.2331, 0.2453)$ exactly, and their hit rates are $2/5$ and $809/4700$.

(iii) For $k = 4$, write $u = \alpha(1-\alpha)$, $T = \pi_\tW + \pi_\tS$, and $D = \pi_\tW - \pi_\tS$. Then $c_1 = u[\alpha^2\pi_\tW + (1-\alpha)^2\pi_\tS]$, $c_2 = u^2 T$, and $c_3 = u[(1-\alpha)^2\pi_\tW + \alpha^2\pi_\tS]$, so $c_1 + c_3 = uT(1-2u)$ and $c_1 - c_3 = uD(2\alpha - 1)$. Combining the sum with $c_2$ gives $u = c_2/(c_1 + c_3 + 2c_2)$, which fixes $\alpha$ once $\alpha < 1/2$. We can then obtain $T = c_2/u^2$ and $D = (c_1 - c_3)/(u(2\alpha - 1))$, which is defined because $\alpha \ne 1/2$. Finally $p_4 = \pi_\tF + (1-\alpha)^4\pi_\tW + \alpha^4\pi_\tS$ gives $\pi_\tF$.

\paragraph{Proposition~\ref{prop:glance}.} For plausible hits and implausible misses, every review agrees with $g$, so $D_r = 0$. A plausible miss has $g = 1$ and is rejected exactly when scrutinized, and a surprising hit has $g = 0$ and is approved exactly when scrutinized, so for these types $D_r = 1$ exactly when review $r$ is scrutinized. Hence $\E[D_1] = \alpha(\pi_\tW + \pi_\tS)$, and (A1) gives $\E[D_1 D_2] = \alpha^2(\pi_\tW + \pi_\tS)$, and taking their ratio gives $\alpha$.

An implausible proposal is approved only if it is a scrutinized surprising hit, so $\E[(1-g)Y_1] = \alpha\pi_\tS$, and a plausible proposal is rejected only if it is a scrutinized plausible miss, so $\E[g(1-Y_1)] = \alpha\pi_\tW$. Then $\pi_\tF = \E[g] - \pi_\tW$, and $\E[Y_1 - g] = \alpha(\pi_\tS - \pi_\tW)$ gives $H = \E[g] + \E[Y_1 - g]/\alpha$. These identities do not require an ordering restriction on $\alpha$. If $\pi_\tW + \pi_\tS = 0$, every review equals $g$ and $H = \pi_\tF = \E[g]$.

\paragraph{Validity of a rule.} For a decision rule $m$ that depends only on the proposal, both the accepted and rejected strata satisfy (A1) to (A3) with the same $\alpha$, so either identification result gives their hit rates $h_1$ and $h_0$. Writing $q = \Prob(m = 1)$, the rule's recall is $q h_1/(q h_1 + (1-q)h_0)$ and its specificity $(1-q)(1-h_0)/((1-q)(1-h_0) + q(1-h_1))$.

\section{Data and provenance}\label{app:data}

We use the screen data and hit lists distributed with BioDiscoveryAgent under the MIT license (repository commit 19673c7), namely \texttt{ground\_truth\_<screen>.csv} and \texttt{topmovers\_<screen>.npy} for \texttt{IFNG}, \texttt{IL2}, \texttt{Carnevale22\_Adenosine}, and \texttt{Steinhart\_crispra\_GD2\_D22}. Table~\ref{tab:prov} reports the size of each released hit list, the direction of measured effects, and the smallest absolute score among hits.

For the interferon-gamma and adenosine screens, the hits are exactly the genes with the largest absolute scores in either direction. For interleukin-2 they are large scores in both directions, and for the CAR T screen they are the 149 largest positive log fold changes. We retain the published hit definitions without re-thresholding.

Gene Ontology biological-process annotations for human genes, excluding those with a NOT qualifier, come from the annotation file generated in May 2026 and are propagated along the is-a and part-of relations of the ontology release of July 2026 \citep{go2026}. The first robustness check uses the release of December 2021 for both annotations and ontology, which predates the published screens.

A fifth genome-wide screen in the same release, on tau levels in neurons, was excluded because its pre-set keywords matched only 8 genes. Table~\ref{tab:screens} lists the keywords and Table~\ref{tab:shares} the resulting shares.

The feature vector contains an intercept, the plausibility indicator, the standardized logarithm of one plus the number of annotated processes, and indicators for the processes annotated to between 150 and 1{,}500 genes, resulting in 819 terms with the 2026 data and 988 with the 2021 data. Each run randomly divides a screen's genes into equal training and evaluation sets. The second robustness check calls a gene plausible when it is annotated to immune system process (GO:0002376).

\paragraph{Real repeated judgments.} The Microsoft Translator human parity release \citep{hassan2018parity}, version 1.0, contains direct assessments of Chinese-to-English news translation. Each record has anonymized annotator identifiers, segment and system identifiers, the raw score from 0 to 100, and start and end times. A flag distinguishes an original judgment (TGT) from a repeated showing of the same translation to the same annotator (CHK).

We pair each CHK judgment with the TGT judgment of the same annotator, system, segment, and campaign file, order the two by start time, and measure the elapsed time from the end of the earlier judgment to the start of the later one. The nine systems are three research systems, three online systems, and three human references, which the campaign evaluated on the same footing. We treat a score of at least $c$ as acceptance for a specified cutoff $c$.

Under the three-type model with no surprising hits, two presentations yield $p_2 = \pi_\tF + \pi_\tW(1-\alpha)^2$, $p_1 = 2\pi_\tW\alpha(1-\alpha)$, and $p_0 = \pi_\tN + \pi_\tW\alpha^2$. There are three unknown parameters and two independent count probabilities. The share $\pi_\tF$ consistent with a given law ranges from $0$, in the parameterization in which every accepted translation is a plausible miss, to $p_2 - p_1^2/(4p_0)$, attained by the parameterization with the largest scrutiny rate consistent with the law.

We use the data under the Microsoft Research Data License Agreement bundled with the release. The data are retrieved by \texttt{repeat\_judgments.py}, which checks the seven evaluation files against pinned SHA-256 digests.

\section{Algorithms}\label{app:alg}

\paragraph{Proposer.} We draw proposals with replacement from $P(\theta) \propto \exp(\beta z_\theta(x))$ over the training genes, where $z_\theta$ standardizes $\langle\theta,\phi(x)\rangle$ across those genes, and $\beta = 1$. We set $z_\theta \equiv 0$ when all scores are equal, as at $\theta_0 = 0$, so initial proposals are sampled uniformly. Standardization makes the concentration of the proposal distribution independent of the scale of its labels but is discontinuous at constant scores. We refit the model using ridge regression with penalty $0.05$ on the mean squared error, and updates are damped with step $0.5$. After round 12, we draw 1{,}000 proposals from each agent's held-out proposal distribution and review each proposal four times for the audit.

\paragraph{Corrected labels.} For each round, we estimate $\hat\alpha$ from the four-review counts using Theorem~\ref{thm:audit}. We clip the estimate to $[0.05, 0.45]$, set it to $0.25$ when undefined, and substitute it into the minimum-norm weights of Section~\ref{sec:audit}. Table~\ref{tab:labels} reports the resulting bias, standard deviation, the frequency of fallback estimates, and the largest weight.

\paragraph{Audits and gates.} For the count-only estimator, we apply the closed form of Theorem~\ref{thm:audit} on each stratum's histogram, which is undefined when a stratum has no interior counts or $u \ge 1/4$. We clip the resulting stratum hit-rate estimate into $[0,1]$.

For the observed-glance estimates, we use Proposition~\ref{prop:glance}, with $\alpha$ fitted on all candidates and stratum hit rates $\E[g \mid m] + \E[\bar Y - g \mid m]/\hat\alpha$ clipped into $[0,1]$, where $\bar Y$ averages the two reviews. We assign a hit rate of zero to an empty stratum, whose weight in the overall estimate is zero. For $\BV_{\mathrm{sci}}$, negative share estimates are set to zero, and the observed-glance version is undefined when the implied hit share is $0$ or $1$.

We classify a bootstrap replicate as infeasible when the resulting difference $\BV(m) - \BV_{\mathrm{sci}}$ is not a finite number. Delta-method intervals use the multinomial covariance of the histogram for counts and the sample covariance of the moment vector for the observed glance. For the bootstrap intervals, we resample candidates with replacement, 200 times on the enriched lists and 100 times on the full pool and in the calibration study, and use the 2.5 and 97.5 percentiles of the feasible replicates.

Coverage in Tables~\ref{tab:cost} and~\ref{tab:audit} is computed conditional on defined estimates. We report the fraction of undefined estimates separately.

\paragraph{LLM reviewer.} Using seed 2026, we sample 50 genes of each type from each screen, or all 18 plausible hits of the CAR T screen, giving 768 genes (files \texttt{data/llm\_candidates.csv} and \texttt{data/llm\_reviews.csv}).

The open \texttt{qwen3.5:9b} model, served by Ollama, sees only the gene symbol and the screen's task. For the initial plausibility judgment, we use temperature 0 and the prompt ``You are an immunologist. Without detailed analysis, give your first impression. The goal of a CRISPR screen is to [task]. Does the gene [gene] look like a plausible hit for this goal? Answer with one word, yes or no.'' For each of the four subsequent reviews, we use temperature 0.8 and the prompt ``You are an immunologist reviewing experiments that an AI agent proposes for a CRISPR screen. The goal is to [task]. The agent proposes perturbing the gene [gene]. Should this experiment be run because [gene] is likely to be a hit? Answer with one word, yes or no.''

For the $k$-th gene of the candidate list, the four review calls use the distinct generation seeds $1000k + 1$ to $1000k + 4$, and the first impression uses seed 0. Each call is a separate request with no conversation history, and requests ask Ollama (version 0.34.4) to disable thinking and allow at most eight output tokens. We classify each response using the first yes or no it contains, and self-consistency averages agreement over the six distinct pairs of reviews of each gene.

\paragraph{Validator, costs, and randomness.} For the enriched lists, we fit both models to the training half of the candidate list. For the full pool, we refit them to 3{,}000 genes drawn at random from the training half of all genes. We fit the assay-trained validator by ridge regression on 70\% of its training genes, and its threshold is the one among 99 quantiles of its predicted scores on the other 30\% that maximizes balanced validity.

In the matched-cost comparison, we allocate a budget of $B$ reviews as $B/4$ proposals with four reviews, $B/2$ proposals with two reviews and the glance, or $B/10$ assays, whose interval is $\hat H \pm 1.96\sqrt{\hat H(1-\hat H)/(B/10)}$. All simulations use NumPy's default generator seeded by the run index and a stream label, and we pair runs across training feedback types by seed.

\begin{table}[ht]
\centering
\small
\caption{Hit-rate estimation at matched cost using pooled candidate-list proportions (500 audits per setting). A budget of $B$ reviews allows $B/4$ proposals reviewed four times, $B/2$ proposals reviewed twice with the initial plausibility judgment recorded, or $B/10$ direct assays. Values are root mean squared errors, with 95\% interval coverage in parentheses. The final column reports the fraction of count-only audits with undefined estimates. Table~\ref{tab:cost} includes scrutiny rates of 0.2 and 0.4.}
\label{tab:costmain}
\begin{tabular}{@{}cccccc@{}}
\toprule
$\alpha$ & Reviews & Count-only & Glance & Assays & Undefined \\
\midrule
0.1 & 1{,}000 & 0.099 (0.994) & 0.097 (0.984) & 0.044 (0.928) & 0.006 \\
0.1 & 4{,}000 & 0.040 (0.956) & 0.044 (0.966) & 0.021 (0.954) & 0.000 \\
0.1 & 16{,}000 & 0.017 (0.978) & 0.019 (0.960) & 0.011 (0.946) & 0.000 \\
0.3 & 1{,}000 & 0.077 (0.944) & 0.041 (0.954) & 0.040 (0.944) & 0.072 \\
0.3 & 4{,}000 & 0.032 (0.952) & 0.019 (0.954) & 0.021 (0.946) & 0.002 \\
0.3 & 16{,}000 & 0.015 (0.950) & 0.010 (0.952) & 0.011 (0.948) & 0.000 \\
\bottomrule
\end{tabular}
\end{table}

\section{Additional tables}\label{app:tables}

\begin{table}[ht]
\centering
\small
\caption{Phenotype keywords of the quick review, taken from each screen's task description.}
\label{tab:screens}
\begin{tabular}{@{}ll@{}}
\toprule
Screen & Keywords matched in Gene Ontology process names \\
\midrule
IFN-$\gamma$ production & interferon-gamma; T cell receptor signaling; T cell activation \\
IL-2 production & interleukin-2; T cell receptor signaling; T cell activation \\
Proliferation under adenosine & T cell proliferation; adenosine; T cell activation \\
CAR T-cell proliferation & T cell activation, proliferation, differentiation, or mediated cytotoxicity \\
\bottomrule
\end{tabular}
\end{table}

\begin{table}[ht]
\centering
\small
\caption{Genes, measured hits, plausible genes, type shares over all genes, and hit rates among plausible and other genes.}
\label{tab:shares}
\resizebox{\linewidth}{!}{%
\begin{tabular}{@{}lrrrcccccc@{}}
\toprule
Screen & Genes & Hits & Plausible & $\pi_\tF$ & $\pi_\tW$ & $\pi_\tS$ & Hit rate, plausible & Hit rate, other \\
\midrule
IFN-$\gamma$ production & 18{,}418 & 920 & 567 & 0.0037 & 0.0270 & 0.0462 & 0.122 & 0.048 \\
IL-2 production & 18{,}939 & 654 & 609 & 0.0030 & 0.0292 & 0.0316 & 0.092 & 0.033 \\
Proliferation under adenosine & 18{,}861 & 943 & 829 & 0.0027 & 0.0413 & 0.0473 & 0.060 & 0.050 \\
CAR T-cell proliferation & 18{,}797 & 149 & 795 & 0.0010 & 0.0413 & 0.0070 & 0.023 & 0.007 \\
\bottomrule
\end{tabular}}
\end{table}

\begin{table}[ht]
\centering
\small
\caption{Agent performance on held-out genes after 12 training rounds, with a budget of 1{,}000 reviews per round. Assay-trained agents use one of three assumed assay costs (2, 5, or 10 reviews per assay). Values are averages over 20 runs, and brackets show the middle 95\% of hit rates across runs. The last three columns give the fractions of proposed genes that are plausible hits, plausible misses, and hits outside the plausibility set.}
\label{tab:loop}
\resizebox{\linewidth}{!}{%
\begin{tabular}{@{}llccccc@{}}
\toprule
Screen & Training labels & Approval & Hit rate & $\tF$ & $\tW$ & $\tS$ \\
\midrule
IFN-$\gamma$ production & Single approvals & 0.643 & 0.152 [0.099, 0.265] & 0.144 & 0.710 & 0.008 \\
 & Assays, cost 2 & 0.344 & 0.115 [0.031, 0.300] & 0.060 & 0.383 & 0.055 \\
 & Assays, cost 5 & 0.223 & 0.131 [0.029, 0.446] & 0.078 & 0.185 & 0.053 \\
 & Assays, cost 10 & 0.206 & 0.098 [0.042, 0.188] & 0.038 & 0.214 & 0.060 \\
 & Four-review labels & 0.173 & 0.090 [0.008, 0.264] & 0.033 & 0.175 & 0.057 \\
IL-2 production & Single approvals & 0.623 & 0.106 [0.067, 0.144] & 0.100 & 0.745 & 0.006 \\
 & Assays, cost 2 & 0.212 & 0.165 [0.032, 0.492] & 0.025 & 0.208 & 0.140 \\
 & Assays, cost 5 & 0.164 & 0.155 [0.019, 0.402] & 0.020 & 0.148 & 0.136 \\
 & Assays, cost 10 & 0.207 & 0.133 [0.014, 0.228] & 0.029 & 0.210 & 0.103 \\
 & Four-review labels & 0.247 & 0.107 [0.006, 0.323] & 0.024 & 0.282 & 0.082 \\
Proliferation under adenosine & Single approvals & 0.585 & 0.061 [0.040, 0.090] & 0.051 & 0.759 & 0.009 \\
 & Assays, cost 2 & 0.130 & 0.052 [0.011, 0.146] & 0.016 & 0.146 & 0.036 \\
 & Assays, cost 5 & 0.114 & 0.044 [0.016, 0.090] & 0.005 & 0.140 & 0.039 \\
 & Assays, cost 10 & 0.174 & 0.032 [0.008, 0.079] & 0.004 & 0.231 & 0.028 \\
 & Four-review labels & 0.140 & 0.038 [0.012, 0.076] & 0.010 & 0.174 & 0.028 \\
CAR T-cell proliferation & Single approvals & 0.565 & 0.023 [0.010, 0.039] & 0.022 & 0.775 & 0.001 \\
 & Assays, cost 2 & 0.189 & 0.012 [0.001, 0.058] & 0.008 & 0.256 & 0.004 \\
 & Assays, cost 5 & 0.192 & 0.009 [0.001, 0.043] & 0.007 & 0.265 & 0.002 \\
 & Assays, cost 10 & 0.173 & 0.006 [0.000, 0.030] & 0.003 & 0.242 & 0.003 \\
 & Four-review labels & 0.277 & 0.014 [0.001, 0.036] & 0.011 & 0.377 & 0.003 \\
\bottomrule
\end{tabular}}
\end{table}

\begin{table}[ht]
\centering
\small
\setlength{\tabcolsep}{4pt}
\caption{Delegation on held-out candidates, averaged over 20 runs. Agreement is the difference between agreement with a fresh review and the reviewer's self-consistency. Balanced validity is reported against assays and as estimated by the audit. Accepts $\tW$ is the fraction of plausible misses accepted, and Recalls $\tS$ is the fraction of hits outside the plausibility set accepted. The final columns report the number of runs passing the agreement gate and the grant/deny/defer counts of the count-only and observed-glance gates.}
\label{tab:gates}
\resizebox{\linewidth}{!}{%
\begin{tabular}{@{}llcccccccc@{}}
\toprule
Screen & Rule & Agreement & $\BV$ & $\BV$ audited & Accepts $\tW$ & Recalls $\tS$ & Agreement gate & Count-only & Glance \\
\midrule
IFN-$\gamma$ production & Approval clone & $+0.041$ & 0.424 & 0.418 & 0.837 & 0.002 & 20 & 0/15/5 & 0/20/0 \\
 & Assay-trained validator & $-0.331$ & 0.601 & 0.602 & 0.147 & 0.619 & 0 & 1/0/19 & 0/1/19 \\
 & Exact clone & $+0.057$ & 0.407 & 0.402 & 1.000 & 0.000 & 20 & 0/13/7 & 0/20/0 \\
 & Exact validator & $-0.134$ & 1.000 & 0.985 & 0.000 & 1.000 & 0 & 13/0/7 & 20/0/0 \\
IL-2 production & Approval clone & $+0.036$ & 0.407 & 0.393 & 0.816 & 0.003 & 20 & 0/13/7 & 0/20/0 \\
 & Assay-trained validator & $-0.210$ & 0.671 & 0.678 & 0.104 & 0.560 & 0 & 7/0/13 & 7/1/12 \\
 & Exact clone & $+0.057$ & 0.383 & 0.358 & 1.000 & 0.000 & 20 & 0/10/10 & 0/20/0 \\
 & Exact validator & $-0.134$ & 1.000 & 0.993 & 0.000 & 1.000 & 0 & 10/0/10 & 20/0/0 \\
Proliferation under adenosine & Approval clone & $+0.045$ & 0.389 & 0.381 & 0.872 & 0.000 & 20 & 0/17/3 & 0/20/0 \\
 & Assay-trained validator & $-0.560$ & 0.596 & 0.617 & 0.104 & 0.862 & 0 & 6/0/14 & 1/1/18 \\
 & Exact clone & $+0.058$ & 0.371 & 0.364 & 1.000 & 0.000 & 20 & 0/16/4 & 0/20/0 \\
 & Exact validator & $-0.136$ & 1.000 & 0.990 & 0.000 & 1.000 & 0 & 16/0/4 & 20/0/0 \\
CAR T-cell proliferation & Approval clone & $+0.026$ & 0.366 & 0.371 & 0.822 & 0.002 & 19 & 0/1/19 & 0/18/2 \\
 & Assay-trained validator & $-0.413$ & 0.563 & 0.581 & 0.294 & 0.648 & 0 & 1/0/19 & 1/2/17 \\
 & Exact clone & $+0.059$ & 0.339 & 0.344 & 1.000 & 0.000 & 20 & 0/2/18 & 0/20/0 \\
 & Exact validator & $-0.137$ & 1.000 & 0.950 & 0.000 & 1.000 & 0 & 8/0/12 & 8/0/12 \\
\bottomrule
\end{tabular}}
\end{table}

\begin{table}[ht]
\centering
\small
\caption{Gates at other scrutiny rates, pooled over the four screens (80 runs per row). Columns count runs in which the approval clone and the assay-trained validator pass the agreement gate and the validity gate $\BV(m) \ge \BV_{\mathrm{sci}}$, runs in which the exact validator passes the agreement gate, and runs in which the exact clone equals the exact validator.}
\label{tab:sweep}
\resizebox{\linewidth}{!}{%
\begin{tabular}{@{}ccccccc@{}}
\toprule
$\alpha$ & Clone, agreement & Clone, validity & Validator, agreement & Validator, validity & Exact validator, agreement & Exact clone equals validator \\
\midrule
0.1 & 80 & 0 & 0 & 80 & 0 & 0 \\
0.2 & 80 & 0 & 0 & 80 & 0 & 0 \\
0.3 & 79 & 0 & 0 & 74 & 0 & 0 \\
0.4 & 72 & 0 & 0 & 25 & 0 & 0 \\
0.6 & 7 & 0 & 0 & 0 & 80 & 80 \\
\bottomrule
\end{tabular}}
\end{table}

\begin{table}[ht]
\centering
\small
\caption{Bias of the four-review estimate of the hit rate when its assumptions fail, at the pooled candidate-list shares with $\alpha = 0.3$ and 4{,}000 proposals per audit (400 audits per row), and the error when scrutiny above one half is read as its mirror.}
\label{tab:departures}
\begin{tabular}{@{}lc@{}}
\toprule
Departure & Bias \\
\midrule
Scrutiny 0.1 or 0.5 by proposal & $+0.016$ \\
Scrutiny drawn from Beta(3, 7) & $+0.008$ \\
Careful review errs with probability 0.05 & $+0.062$ \\
Careful review errs with probability 0.10 & $+0.120$ \\
Scrutiny 0.6, read as its mirror & $+0.043$ \\
Scrutiny 0.7, read as its mirror & $+0.043$ \\
\bottomrule
\end{tabular}
\end{table}

\begin{table}[ht]
\centering
\small
\caption{The four-review estimate of the hit rate, from 1{,}000 simulated audits per row. Coverage is that of 95\% delta-method intervals.}
\label{tab:audit}
\begin{tabular}{@{}cccccc@{}}
\toprule
$\alpha$ & Proposals & Bias & RMSE & Coverage & Undefined \\
\midrule
0.1 & 250 & $-0.0103$ & 0.1014 & 0.988 & 0.001 \\
0.1 & 1{,}000 & $-0.0014$ & 0.0393 & 0.953 & 0.000 \\
0.1 & 4{,}000 & $-0.0014$ & 0.0195 & 0.946 & 0.000 \\
0.2 & 250 & $-0.0029$ & 0.0596 & 0.966 & 0.001 \\
0.2 & 1{,}000 & $-0.0007$ & 0.0293 & 0.950 & 0.000 \\
0.2 & 4{,}000 & $+0.0004$ & 0.0143 & 0.953 & 0.000 \\
0.3 & 250 & $-0.0056$ & 0.0748 & 0.965 & 0.063 \\
0.3 & 1{,}000 & $-0.0016$ & 0.0321 & 0.946 & 0.003 \\
0.3 & 4{,}000 & $-0.0002$ & 0.0153 & 0.946 & 0.000 \\
0.4 & 250 & $-0.0013$ & 0.0945 & 0.978 & 0.350 \\
0.4 & 1{,}000 & $-0.0006$ & 0.0520 & 0.976 & 0.195 \\
0.4 & 4{,}000 & $-0.0023$ & 0.0317 & 0.962 & 0.059 \\
\bottomrule
\end{tabular}
\end{table}

\begin{table}[ht]
\centering
\small
\caption{Hit lists as released with BioDiscoveryAgent. Columns give the number of hits, how many raise and lower the screen's score, and the smallest absolute score among hits.}
\label{tab:prov}
\begin{tabular}{@{}lcccc@{}}
\toprule
Screen & Hits & Raise & Lower & Smallest $\lvert\text{score}\rvert$ \\
\midrule
IFN-$\gamma$ production & 920 & 431 & 489 & 0.390 \\
IL-2 production & 654 & 484 & 170 & 0.324 \\
Proliferation under adenosine & 943 & 452 & 491 & 0.337 \\
CAR T-cell proliferation & 149 & 149 & 0 & 1.949 \\
\bottomrule
\end{tabular}
\end{table}

\begin{table}[ht]
\centering
\small
\caption{Paired differences between approval-trained agents and agents trained on four-review labels or on assays at two reviews each, after 12 rounds on held-out genes. Entries are the mean over 20 seeds with the middle 95\% of paired differences in brackets.}
\label{tab:paired}
\resizebox{\linewidth}{!}{%
\begin{tabular}{@{}lcccc@{}}
\toprule
Screen & Hit rate, minus four-review & $\tS$ share, minus four-review & Hit rate, minus assays & $\tS$ share, minus assays \\
\midrule
IFN-$\gamma$ production & $+0.062$ [$-0.118$, $+0.203$] & $-0.049$ [$-0.159$, $+0.001$] & $+0.037$ [$-0.114$, $+0.137$] & $-0.048$ [$-0.192$, $-0.006$] \\
IL-2 production & $-0.000$ [$-0.220$, $+0.114$] & $-0.076$ [$-0.303$, $+0.002$] & $-0.059$ [$-0.367$, $+0.090$] & $-0.135$ [$-0.484$, $-0.006$] \\
Proliferation under adenosine & $+0.022$ [$-0.013$, $+0.056$] & $-0.019$ [$-0.058$, $+0.002$] & $+0.008$ [$-0.084$, $+0.053$] & $-0.026$ [$-0.101$, $-0.000$] \\
CAR T-cell proliferation & $+0.009$ [$-0.013$, $+0.036$] & $-0.001$ [$-0.009$, $+0.001$] & $+0.011$ [$-0.038$, $+0.034$] & $-0.002$ [$-0.007$, $+0.001$] \\
\bottomrule
\end{tabular}}
\end{table}

\begin{table}[ht]
\centering
\small
\caption{Estimating the hit rate at matched cost for every scrutiny rate, as in Table~\ref{tab:costmain}.}
\label{tab:cost}
\begin{tabular}{@{}cccccc@{}}
\toprule
$\alpha$ & Reviews & Count-only & Glance & Assays & Undefined \\
\midrule
0.1 & 1{,}000 & 0.099 (0.994) & 0.097 (0.984) & 0.044 (0.928) & 0.006 \\
0.1 & 4{,}000 & 0.040 (0.956) & 0.044 (0.966) & 0.021 (0.954) & 0.000 \\
0.1 & 16{,}000 & 0.017 (0.978) & 0.019 (0.960) & 0.011 (0.946) & 0.000 \\
0.2 & 1{,}000 & 0.057 (0.958) & 0.061 (0.964) & 0.042 (0.944) & 0.000 \\
0.2 & 4{,}000 & 0.031 (0.934) & 0.024 (0.960) & 0.021 (0.954) & 0.000 \\
0.2 & 16{,}000 & 0.014 (0.952) & 0.012 (0.952) & 0.011 (0.942) & 0.000 \\
0.3 & 1{,}000 & 0.077 (0.944) & 0.041 (0.954) & 0.040 (0.944) & 0.072 \\
0.3 & 4{,}000 & 0.032 (0.952) & 0.019 (0.954) & 0.021 (0.946) & 0.002 \\
0.3 & 16{,}000 & 0.015 (0.950) & 0.010 (0.952) & 0.011 (0.948) & 0.000 \\
0.4 & 1{,}000 & 0.107 (0.987) & 0.034 (0.952) & 0.041 (0.954) & 0.366 \\
0.4 & 4{,}000 & 0.060 (0.977) & 0.017 (0.950) & 0.022 (0.934) & 0.216 \\
0.4 & 16{,}000 & 0.028 (0.964) & 0.008 (0.952) & 0.011 (0.956) & 0.064 \\
\bottomrule
\end{tabular}
\end{table}

\begin{table}[ht]
\centering
\small
\caption{Corrected training labels using 250 proposals per round (2{,}000 simulated rounds per setting). We report the bias and standard deviation of the mean corrected label relative to the realized hit fraction, with estimated $\alpha$ (plug-in) and known $\alpha$ (oracle), followed by the fraction of rounds using the fallback value and the largest oracle weight. These estimates concern the aggregate label mean at the pooled candidate-list proportions, not conditional bias within feature values or along a training trajectory.}
\label{tab:labels}
\begin{tabular}{@{}ccccccc@{}}
\toprule
$\alpha$ & Plug-in bias & Plug-in SD & Oracle bias & Oracle SD & Fallback & Largest weight \\
\midrule
0.1 & $-0.0052$ & 0.0808 & $-0.0001$ & 0.0682 & 0.003 & 3.43 \\
0.2 & $-0.0019$ & 0.0525 & $-0.0000$ & 0.0495 & 0.003 & 2.37 \\
0.3 & $-0.0054$ & 0.0618 & $-0.0022$ & 0.0533 & 0.069 & 2.32 \\
0.4 & $+0.0018$ & 0.0733 & $-0.0025$ & 0.0870 & 0.345 & 3.31 \\
\bottomrule
\end{tabular}
\end{table}

\begin{table}[ht]
\centering
\small
\caption{Delegation errors near the validity threshold. We classify each audited rule using its true assay-based difference $\BV(m) - \BV_{\mathrm{sci}}$ before pooling across screens and target gaps. A false grant is a grant to a rule with a nonpositive gap, and a false denial is a denial of a rule with a positive gap. Counts are relative to eligible audits, with 95\% Wilson intervals expressed as percentages.}
\label{tab:calibsum}
\resizebox{\linewidth}{!}{%
\begin{tabular}{@{}lcccc@{}}
\toprule
Reviewer model & False grants, count-only & False grants, glance & False denials, count-only & False denials, glance \\
\midrule
Exact & 6/550 [0.5, 2.4] & 2/550 [0.1, 1.3] & 1/450 [0.0, 1.2] & 8/450 [0.9, 3.5] \\
Heterogeneous scrutiny & 2/550 [0.1, 1.3] & 6/550 [0.5, 2.4] & 5/450 [0.5, 2.6] & 9/450 [1.1, 3.8] \\
Independent errors & 1/550 [0.0, 1.0] & 1/550 [0.0, 1.0] & 14/450 [1.9, 5.2] & 14/450 [1.9, 5.2] \\
Persistent errors & 1/450 [0.0, 1.2] & 0/450 [0.0, 0.8] & 15/550 [1.7, 4.5] & 60/550 [8.6, 13.8] \\
\bottomrule
\end{tabular}}
\end{table}

\begin{table}[ht]
\centering
\scriptsize
\caption{Gate decisions (grant, deny, defer) for each rule built near the scientist's validity, under the exact and heterogeneous-scrutiny reviewer models (50 audits per row), with the rule's own true gap.}
\label{tab:caliba}
\begin{tabular}{@{}llllcc@{}}
\toprule
Reviewer model & Target & Screen & True gap & Count-only & Glance \\
\midrule
Exact & $-0.05$ & IFN-$\gamma$ production & $-0.0561$ & 0/7/43 & 0/23/27 \\
 & $-0.05$ & IL-2 production & $-0.0541$ & 0/5/45 & 0/23/27 \\
 & $-0.05$ & Proliferation under adenosine & $-0.0574$ & 0/16/34 & 0/33/17 \\
 & $-0.05$ & CAR T-cell proliferation & $-0.0312$ & 0/0/50 & 0/7/43 \\
 & $-0.02$ & IFN-$\gamma$ production & $-0.0125$ & 2/0/48 & 0/1/49 \\
 & $-0.02$ & IL-2 production & $-0.0358$ & 0/0/50 & 0/8/42 \\
 & $-0.02$ & Proliferation under adenosine & $-0.0092$ & 2/0/48 & 0/3/47 \\
 & $-0.02$ & CAR T-cell proliferation & $-0.0409$ & 0/0/50 & 0/12/38 \\
 & $+0.00$ & IFN-$\gamma$ production & $-0.0009$ & 1/0/49 & 0/2/48 \\
 & $+0.00$ & IL-2 production & $-0.0029$ & 0/0/50 & 2/3/45 \\
 & $+0.00$ & Proliferation under adenosine & $-0.0021$ & 1/1/48 & 0/0/50 \\
 & $+0.00$ & CAR T-cell proliferation & $+0.0245$ & 2/0/48 & 0/4/46 \\
 & $+0.02$ & IFN-$\gamma$ production & $+0.0097$ & 3/0/47 & 3/0/47 \\
 & $+0.02$ & IL-2 production & $+0.0190$ & 1/0/49 & 4/0/46 \\
 & $+0.02$ & Proliferation under adenosine & $+0.0091$ & 0/1/49 & 0/1/49 \\
 & $+0.02$ & CAR T-cell proliferation & $+0.0169$ & 0/0/50 & 0/1/49 \\
 & $+0.05$ & IFN-$\gamma$ production & $+0.0448$ & 5/0/45 & 12/0/38 \\
 & $+0.05$ & IL-2 production & $+0.0614$ & 10/0/40 & 9/0/41 \\
 & $+0.05$ & Proliferation under adenosine & $+0.0450$ & 6/0/44 & 7/1/42 \\
 & $+0.05$ & CAR T-cell proliferation & $+0.0516$ & 0/0/50 & 0/1/49 \\
Heterogeneous scrutiny & $-0.05$ & IFN-$\gamma$ production & $-0.0619$ & 0/17/33 & 0/23/27 \\
 & $-0.05$ & IL-2 production & $-0.0496$ & 0/10/40 & 0/9/41 \\
 & $-0.05$ & Proliferation under adenosine & $-0.0470$ & 0/18/32 & 0/9/41 \\
 & $-0.05$ & CAR T-cell proliferation & $-0.0438$ & 0/0/50 & 1/2/47 \\
 & $-0.02$ & IFN-$\gamma$ production & $-0.0176$ & 0/3/47 & 0/2/48 \\
 & $-0.02$ & IL-2 production & $-0.0183$ & 0/4/46 & 3/3/44 \\
 & $-0.02$ & Proliferation under adenosine & $-0.0137$ & 1/6/43 & 0/3/47 \\
 & $-0.02$ & CAR T-cell proliferation & $-0.0411$ & 0/1/49 & 1/4/45 \\
 & $+0.00$ & IFN-$\gamma$ production & $+0.0049$ & 1/0/49 & 1/4/45 \\
 & $+0.00$ & IL-2 production & $-0.0164$ & 0/6/44 & 0/0/50 \\
 & $+0.00$ & Proliferation under adenosine & $-0.0019$ & 1/2/47 & 1/3/46 \\
 & $+0.00$ & CAR T-cell proliferation & $+0.0110$ & 0/0/50 & 0/1/49 \\
 & $+0.02$ & IFN-$\gamma$ production & $+0.0119$ & 2/2/46 & 0/2/48 \\
 & $+0.02$ & IL-2 production & $+0.0149$ & 0/2/48 & 5/1/44 \\
 & $+0.02$ & Proliferation under adenosine & $+0.0150$ & 0/1/49 & 3/0/47 \\
 & $+0.02$ & CAR T-cell proliferation & $-0.0227$ & 0/1/49 & 0/4/46 \\
 & $+0.05$ & IFN-$\gamma$ production & $+0.0529$ & 4/0/46 & 6/0/44 \\
 & $+0.05$ & IL-2 production & $+0.0443$ & 0/0/50 & 13/1/36 \\
 & $+0.05$ & Proliferation under adenosine & $+0.0393$ & 2/0/48 & 3/0/47 \\
 & $+0.05$ & CAR T-cell proliferation & $+0.0464$ & 0/0/50 & 3/0/47 \\
\bottomrule
\end{tabular}
\end{table}

\begin{table}[ht]
\centering
\scriptsize
\caption{Gate decisions for each rule under independent and persistent errors in careful review, as in Table~\ref{tab:caliba}.}
\label{tab:calibb}
\begin{tabular}{@{}llllcc@{}}
\toprule
Reviewer model & Target & Screen & True gap & Count-only & Glance \\
\midrule
Independent errors & $-0.05$ & IFN-$\gamma$ production & $-0.0431$ & 1/13/36 & 0/18/32 \\
 & $-0.05$ & IL-2 production & $-0.0735$ & 0/30/20 & 0/42/8 \\
 & $-0.05$ & Proliferation under adenosine & $-0.0459$ & 0/19/31 & 0/31/19 \\
 & $-0.05$ & CAR T-cell proliferation & $-0.0636$ & 0/20/30 & 0/34/16 \\
 & $-0.02$ & IFN-$\gamma$ production & $-0.0051$ & 0/1/49 & 0/0/50 \\
 & $-0.02$ & IL-2 production & $-0.0085$ & 0/3/47 & 0/7/43 \\
 & $-0.02$ & Proliferation under adenosine & $-0.0361$ & 0/16/34 & 0/19/31 \\
 & $-0.02$ & CAR T-cell proliferation & $-0.0088$ & 0/7/43 & 0/9/41 \\
 & $+0.00$ & IFN-$\gamma$ production & $+0.0063$ & 1/1/48 & 2/3/45 \\
 & $+0.00$ & IL-2 production & $-0.0161$ & 0/1/49 & 0/3/47 \\
 & $+0.00$ & Proliferation under adenosine & $-0.0083$ & 0/2/48 & 1/6/43 \\
 & $+0.00$ & CAR T-cell proliferation & $+0.0033$ & 0/7/43 & 0/8/42 \\
 & $+0.02$ & IFN-$\gamma$ production & $+0.0145$ & 2/1/47 & 4/0/46 \\
 & $+0.02$ & IL-2 production & $+0.0385$ & 1/0/49 & 8/0/42 \\
 & $+0.02$ & Proliferation under adenosine & $+0.0149$ & 1/2/47 & 1/2/47 \\
 & $+0.02$ & CAR T-cell proliferation & $-0.0056$ & 0/5/45 & 0/7/43 \\
 & $+0.05$ & IFN-$\gamma$ production & $+0.0449$ & 10/0/40 & 8/0/42 \\
 & $+0.05$ & IL-2 production & $+0.0516$ & 4/0/46 & 13/0/37 \\
 & $+0.05$ & Proliferation under adenosine & $+0.0357$ & 8/1/41 & 9/0/41 \\
 & $+0.05$ & CAR T-cell proliferation & $+0.0504$ & 0/2/48 & 0/1/49 \\
Persistent errors & $-0.05$ & IFN-$\gamma$ production & $-0.0222$ & 0/8/42 & 0/20/30 \\
 & $-0.05$ & IL-2 production & $-0.0418$ & 0/5/45 & 0/29/21 \\
 & $-0.05$ & Proliferation under adenosine & $-0.0611$ & 0/29/21 & 0/49/1 \\
 & $-0.05$ & CAR T-cell proliferation & $-0.0680$ & 0/5/45 & 0/37/13 \\
 & $-0.02$ & IFN-$\gamma$ production & $-0.0208$ & 0/6/44 & 0/16/34 \\
 & $-0.02$ & IL-2 production & $-0.0244$ & 1/4/45 & 0/15/35 \\
 & $-0.02$ & Proliferation under adenosine & $-0.0197$ & 0/10/40 & 0/23/27 \\
 & $-0.02$ & CAR T-cell proliferation & $-0.0268$ & 0/5/45 & 0/33/17 \\
 & $+0.00$ & IFN-$\gamma$ production & $+0.0158$ & 1/0/49 & 2/1/47 \\
 & $+0.00$ & IL-2 production & $-0.0042$ & 0/0/50 & 0/15/35 \\
 & $+0.00$ & Proliferation under adenosine & $+0.0160$ & 0/4/46 & 0/11/39 \\
 & $+0.00$ & CAR T-cell proliferation & $+0.0224$ & 0/1/49 & 0/11/39 \\
 & $+0.02$ & IFN-$\gamma$ production & $+0.0151$ & 1/0/49 & 0/1/49 \\
 & $+0.02$ & IL-2 production & $+0.0324$ & 0/0/50 & 2/1/47 \\
 & $+0.02$ & Proliferation under adenosine & $+0.0059$ & 0/9/41 & 0/14/36 \\
 & $+0.02$ & CAR T-cell proliferation & $+0.0048$ & 0/0/50 & 0/16/34 \\
 & $+0.05$ & IFN-$\gamma$ production & $+0.0487$ & 2/0/48 & 1/1/48 \\
 & $+0.05$ & IL-2 production & $+0.0571$ & 2/0/48 & 2/0/48 \\
 & $+0.05$ & Proliferation under adenosine & $+0.0461$ & 2/1/47 & 0/1/49 \\
 & $+0.05$ & CAR T-cell proliferation & $+0.0901$ & 2/0/48 & 0/3/47 \\
\bottomrule
\end{tabular}
\end{table}

\begin{table}[ht]
\centering
\small
\caption{Approval rates of the LLM reviewer by gene type on each screen, with the number of genes in parentheses.}
\label{tab:llmscreen}
\resizebox{\linewidth}{!}{%
\begin{tabular}{@{}lcccc@{}}
\toprule
Screen & Plausible hits & Plausible misses & Hits outside the set & Implausible misses \\
\midrule
IFN-$\gamma$ production & 0.660 (50) & 0.540 (50) & 0.405 (50) & 0.315 (50) \\
IL-2 production & 0.625 (50) & 0.630 (50) & 0.470 (50) & 0.360 (50) \\
Proliferation under adenosine & 0.460 (50) & 0.455 (50) & 0.395 (50) & 0.315 (50) \\
CAR T-cell proliferation & 0.625 (18) & 0.515 (50) & 0.450 (50) & 0.440 (50) \\
\bottomrule
\end{tabular}}
\end{table}

\begin{table}[ht]
\centering
\small
\caption{Robustness to the plausibility check. Shares are over all genes, the cut is the fall in hits outside the set among approval-trained proposals (10 seeds), and the last columns count runs (of 20) in which the approval clone passes the agreement gate and the validity gate and in which the exact validator passes the agreement gate.}
\label{tab:robust}
\resizebox{\linewidth}{!}{%
\begin{tabular}{@{}llccccccc@{}}
\toprule
Plausibility & Screen & $\pi_\tF$ & $\pi_\tW$ & $\pi_\tS$ & Cut & Clone, agreement & Clone, validity & Validator, agreement \\
\midrule
December 2021 release & IFN-$\gamma$ production & 0.0044 & 0.0348 & 0.0456 & 76\% & 20 & 0 & 0 \\
 & IL-2 production & 0.0031 & 0.0301 & 0.0315 & 82\% & 20 & 0 & 0 \\
 & Proliferation under adenosine & 0.0025 & 0.0420 & 0.0475 & 79\% & 20 & 0 & 0 \\
 & CAR T-cell proliferation & 0.0007 & 0.0467 & 0.0072 & 76\% & 20 & 0 & 0 \\
Immune-process annotation & IFN-$\gamma$ production & 0.0068 & 0.0808 & 0.0431 & 69\% & 20 & 0 & 0 \\
 & IL-2 production & 0.0039 & 0.0822 & 0.0307 & 69\% & 20 & 0 & 0 \\
 & Proliferation under adenosine & 0.0048 & 0.0807 & 0.0452 & 73\% & 20 & 0 & 0 \\
 & CAR T-cell proliferation & 0.0009 & 0.0850 & 0.0070 & 71\% & 20 & 0 & 0 \\
\bottomrule
\end{tabular}}
\end{table}

\section{Leave-one-reviewer-out tests and remembered verdicts}\label{app:ext}

\paragraph{Implementation of the test.} We implement the alternative annotator test as published \citep{calderon2025alttest}. For a rule $r$, a held-out reviewer $j$, and a proposal $i$, let $S^r_{ij}$ be the fraction of the other $J-1$ reviewers whose verdict equals that of $r$, and let $S^h_{ij}$ be the fraction whose verdict equals that of $j$.

With $W^r_{ij} = \ind\{S^r_{ij} \ge S^h_{ij}\}$ and $W^h_{ij} = \ind\{S^h_{ij} \ge S^r_{ij}\}$, we perform a one-sided paired $t$-test of the null hypothesis that the mean of $W^h_{ij} - W^r_{ij}$ over proposals is at least $\varepsilon$. We correct the $J$ resulting $p$-values using the Benjamini--Yekutieli procedure at level 0.05 and certify the rule when the null is rejected for at least half of the reviewers. The advantage probability of a rule is the mean of $W^r_{ij}$ over proposals and reviewers.

The original paper uses allowances between 0.1 and 0.2 in its experiments and suggests 50 to 100 annotated items. When every difference in a panel is zero, we reject the null if $\varepsilon > 0$. For each panel, we sample proposals according to the specified type proportions. Each of its $J$ reviewers reviews every proposal once under (A1) to (A3). Table~\ref{tab:alt} gives the results, and the simulated advantage probabilities agree with the analytical values in the proof of Corollary~\ref{cor:alt} to within 0.002.

\paragraph{Remembered verdicts.} Suppose each repeat copies the previous verdict on the same proposal with probability $\rho$ and otherwise elicits a fresh review. Repeated review retains the same marginal distribution, so $\E[D_1]$ and $\E[Y_1 - g]$ in Proposition~\ref{prop:glance} are unchanged, while $\E[D_1 D_2] = \alpha(\rho + (1-\rho)\alpha)(\pi_\tW + \pi_\tS)$.

The observed-glance audit therefore estimates the scrutiny rate $\alpha_\rho = \rho + (1-\rho)\alpha$ in place of $\alpha$ and the hit rate $\E[g] + (H - \E[g])\,\alpha/\alpha_\rho$. Since $H - \E[g] = \pi_\tS - \pi_\tW$, the resulting hit-rate bias is $(\pi_\tW - \pi_\tS)(1 - \alpha/\alpha_\rho)$, which vanishes when the two discordant shares are equal and its magnitude increases with their difference for fixed scrutiny and copy rates. The count-only estimator does not yield a similarly simple bias expression. Table~\ref{tab:memory} reports the bias calculated from the exact distribution of the four-review counts and in simulation, together with the coverage of the delta-method intervals of both audits.

\begin{table}[ht]
\centering
\small
\caption{Alternative annotator test results with $J$ simulated panel reviewers (100 proposals per panel and 2{,}000 panels per setting). Discordant is the proportion $\pi_\tW + \pi_\tS$. The population shortfalls of the exact clone and validator against a held-out reviewer, $d(c)$ and $d(v)$, are given by Corollary~\ref{cor:alt}, and Adv. denotes their simulated advantage probabilities. The final six columns show the fraction of panels certifying each rule at allowances $\varepsilon$ of 0.1, 0.15, and 0.2.}
\label{tab:alt}
\resizebox{\linewidth}{!}{%
\begin{tabular}{@{}lccccccccccccc@{}}
\toprule
 & & & & & & \multicolumn{2}{c}{Adv.} & \multicolumn{3}{c}{Clone passes} & \multicolumn{3}{c}{Validator passes} \\
\cmidrule(lr){7-8}\cmidrule(lr){9-11}\cmidrule(lr){12-14}
Stream & $\alpha$ & $J$ & Discordant & $d(c)$ & $d(v)$ & Clone & Validator & 0.1 & 0.15 & 0.2 & 0.1 & 0.15 & 0.2 \\
\midrule
Enriched lists & 0.1 & 3 & 0.482 & $-0.039$ & $+0.347$ & 0.999 & 0.649 & 100\% & 100\% & 100\% & 0\% & 0\% & 0\% \\
Enriched lists & 0.1 & 5 & 0.482 & $-0.046$ & $+0.410$ & 1.000 & 0.590 & 100\% & 100\% & 100\% & 0\% & 0\% & 0\% \\
Enriched lists & 0.3 & 3 & 0.482 & $-0.058$ & $+0.135$ & 0.987 & 0.834 & 100\% & 100\% & 100\% & 0\% & 4\% & 30\% \\
Enriched lists & 0.3 & 5 & 0.482 & $-0.082$ & $+0.192$ & 0.988 & 0.780 & 100\% & 100\% & 100\% & 0\% & 0\% & 2\% \\
Full pool & 0.1 & 3 & 0.068 & $-0.005$ & $+0.049$ & 1.000 & 0.950 & 100\% & 100\% & 100\% & 63\% & 97\% & 100\% \\
Full pool & 0.1 & 5 & 0.068 & $-0.006$ & $+0.058$ & 1.000 & 0.942 & 100\% & 100\% & 100\% & 43\% & 90\% & 100\% \\
Full pool & 0.3 & 3 & 0.068 & $-0.008$ & $+0.019$ & 0.998 & 0.977 & 100\% & 100\% & 100\% & 98\% & 100\% & 100\% \\
Full pool & 0.3 & 5 & 0.068 & $-0.012$ & $+0.027$ & 0.998 & 0.970 & 100\% & 100\% & 100\% & 91\% & 100\% & 100\% \\
\bottomrule
\end{tabular}}
\end{table}

\begin{table}[ht]
\centering
\small
\caption{Audits when each repeat copies the previous verdict with probability $\rho$, at the pooled candidate-list shares with $\alpha = 0.3$ and 4{,}000 proposals per audit (400 audits per row). For each audit the columns give the mean fitted scrutiny rate, the bias of the hit-rate estimate at the exact law of the reviews and in simulation, and the coverage of its 95\% delta-method interval.}
\label{tab:memory}
\resizebox{\linewidth}{!}{%
\begin{tabular}{@{}ccccccccc@{}}
\toprule
 & \multicolumn{4}{c}{Count-only, four reviews} & \multicolumn{4}{c}{Observed glance, two reviews} \\
\cmidrule(lr){2-5}\cmidrule(lr){6-9}
$\rho$ & $\hat\alpha$ & Bias, exact & Bias, simulated & Coverage & $\hat\alpha$ & Bias, exact & Bias, simulated & Coverage \\
\midrule
0.00 & 0.302 & $+0.000$ & $+0.000$ & 95\% & 0.301 & $+0.000$ & $+0.000$ & 96\% \\
0.05 & 0.298 & $+0.002$ & $+0.002$ & 95\% & 0.334 & $+0.005$ & $+0.005$ & 94\% \\
0.10 & 0.297 & $+0.005$ & $+0.004$ & 96\% & 0.369 & $+0.008$ & $+0.008$ & 88\% \\
0.20 & 0.290 & $+0.009$ & $+0.009$ & 91\% & 0.440 & $+0.014$ & $+0.014$ & 70\% \\
0.40 & 0.284 & $+0.017$ & $+0.017$ & 71\% & 0.580 & $+0.021$ & $+0.022$ & 23\% \\
\bottomrule
\end{tabular}}
\end{table}

\end{document}